\documentclass[]{fairmeta}
\microtypesetup{expansion=false}
\usepackage[utf8]{inputenc}
\usepackage{url,array,makecell,colortbl,amsfonts,amsmath,amssymb}
\usepackage{algorithm,algorithmic,newfloat,listings,paracol,titletoc,enumitem,chngcntr,tabularx}
\usepackage{wrapfig}
\DeclareCaptionStyle{ruled}{labelfont=normalfont,labelsep=colon,strut=off}
\floatstyle{ruled}\newfloat{listing}{tb}{lst}{}\floatname{listing}{Listing}

\usepackage{amsmath,amsfonts,bm}

\def\eqref#1{equation~\ref{#1}}

\def\1{\bm{1}}

\DeclareMathAlphabet{\mathsfit}{\encodingdefault}{\sfdefault}{m}{sl}
\SetMathAlphabet{\mathsfit}{bold}{\encodingdefault}{\sfdefault}{bx}{n}

\DeclareRobustCommand{\graygrids}{%
  \begingroup
  \setlength{\fboxsep}{0.6pt}%
  \raisebox{0pt}[0pt][0pt]{\colorbox{gray!30}{gray grids}}%
  \endgroup
}
\newcommand{\psf}[2]{\ensuremath{#1_{\text{\textcolor{teal}{#2}}}}}
\newcommand{\bpsf}[2]{\ensuremath{\mathbf{#1}_{\text{\textcolor{teal}{#2}}}}}

\title{Do World-Action Models Need Dense World Context? Progressive Sparse Forcing for Action DiTs}

\author[1,2]{Hua Hu}
\author[2]{Zikang Zhou}
\author[3]{Chengtai Cao}
\author[2]{Peiliang Li}
\author[2]{Xiaozhi Chen}
\author[1]{Jianping Wang}

\renewcommand{\affiliationlist}{%
\affiliationformat[1]{City University of Hong Kong},
\affiliationformat[2]{Zhuoyu Technology, Shenzhen, China},
\affiliationformat[3]{University of Electronic Science and Technology of China}%
}
\date{\today}
\metadata[Code]{\url{https://github.com/ZYT-AIM/PSF}}

\abstract{World-Action Models (WAMs) built on Diffusion Transformers (DiTs) have become a powerful framework for embodied control, generating actions by denoising action tokens conditioned on visual world states. Across diverse visual conditioning layouts, existing WAMs typically ground action prediction through dense action-to-world attention at every DiT layer. This raises an underexplored question: which visual tokens do noisy action tokens attend to during denoising? Analyzing WAMs under mainstream conditioning layouts, we find that dense conditioning often becomes homogenized across depth and task phases, and frequently anchors on task-irrelevant regions rather than action-relevant physical cues. To make visual grounding adaptive, we introduce Progressive Sparse Forcing (PSF), a general action-to-world conditioning framework that converts dense visual-context aggregation into active visual focusing. PSF couples a depth-decaying sparsity schedule with an end-to-end learned action-world router, forcing noisy action tokens to select denoising-relevant visual context from the original training objective. On robotic manipulation, PSF improves closed-loop success on LIBERO and substantially strengthens zero-shot spatial robustness on LIBERO-Plus. On autonomous driving, it improves long-horizon planning performance across 4K-100K training clips from the PhysicalAI-AV dataset. Beyond accuracy, PSF reaches strong performance \textit{with fewer action denoising steps} and reduces inference computation via sparse conditioning.}

\correspondence{\email{huahu3-c@my.cityu.edu.hk}}

\begin{document}
\maketitle
\section{Introduction}
\label{sec:intro}
World-Action Models (WAMs) built on Diffusion Transformers (DiTs)~\citep{DiT} have emerged as a powerful paradigm for embodied AI, enabling visuomotor policies for robotic manipulation~\citep{cosmos3,dreamzero} and autonomous driving~\citep{tab1,driveva,drivewam}. By casting action generation as a denoising process conditioned on visual world states, these models provide a unified interface between high-dimensional observations and executable controls~\citep{wamsurvey1,wamsurvey2}. Existing WAMs differ mainly in how visual context is exposed to the action branch. In \textit{first-frame conditioning}, noisy action tokens are denoised conditioned only on the initial observation~\citep{fastwam}; in \textit{future-state conditioning}, the action branch additionally leverages future video tokens, either through clean teacher-forced states for inverse dynamics~\citep{mimic-idm,lingbotVA} or through jointly denoised video-action streams~\citep{dreamzero}. Despite these architectural differences, most WAMs share a common design principle: action tokens densely attend to their designated visual tokens across DiT layers.

This dense action-to-world conditioning has been highly effective, yet it leaves a basic aspect of WAMs underexplored: \textit{which visual details are actually used by deep action tokens to denoise executable controls?} Precise control often depends on highly localized physical cues, such as object identity, grasp/contact regions, target placement, nearby traffic participants, or lane-level geometry. However, standard WAMs typically rely on stacking dense action-to-world attention layers, where every action token is given access to the full designated visual sequence throughout the network. This layer-invariant visibility pattern leaves the burden of evidence selection entirely to the learned attention weights. It remains unclear whether \textit{such passive dense access} is sufficient for noisy action tokens at \textit{different depths and denoising states} to isolate the physical cues needed for accurate control. 
Prior studies on video-generation DiTs show that dense attention can become structurally redundant and dominated by repeated local patterns~\citep{ditfastattn,sparsevdit}. Meanwhile, recent analyses of Vision-Language-Action models suggest that action representations often exhibit dispersed or weakly grounded visual attention~\citep{song2026reconvla}. Together, these findings raise doubts that simply stacking dense action-to-world attention layers reliably produces action-aligned visual grounding. However, the action-to-world pathway in WAMs remains largely uncharacterized, despite the action-relevant visual context varying with layer depth, denoising state, and task phase.

\begin{figure}[t] 
    \centering 
    \includegraphics[width=1.0\textwidth]{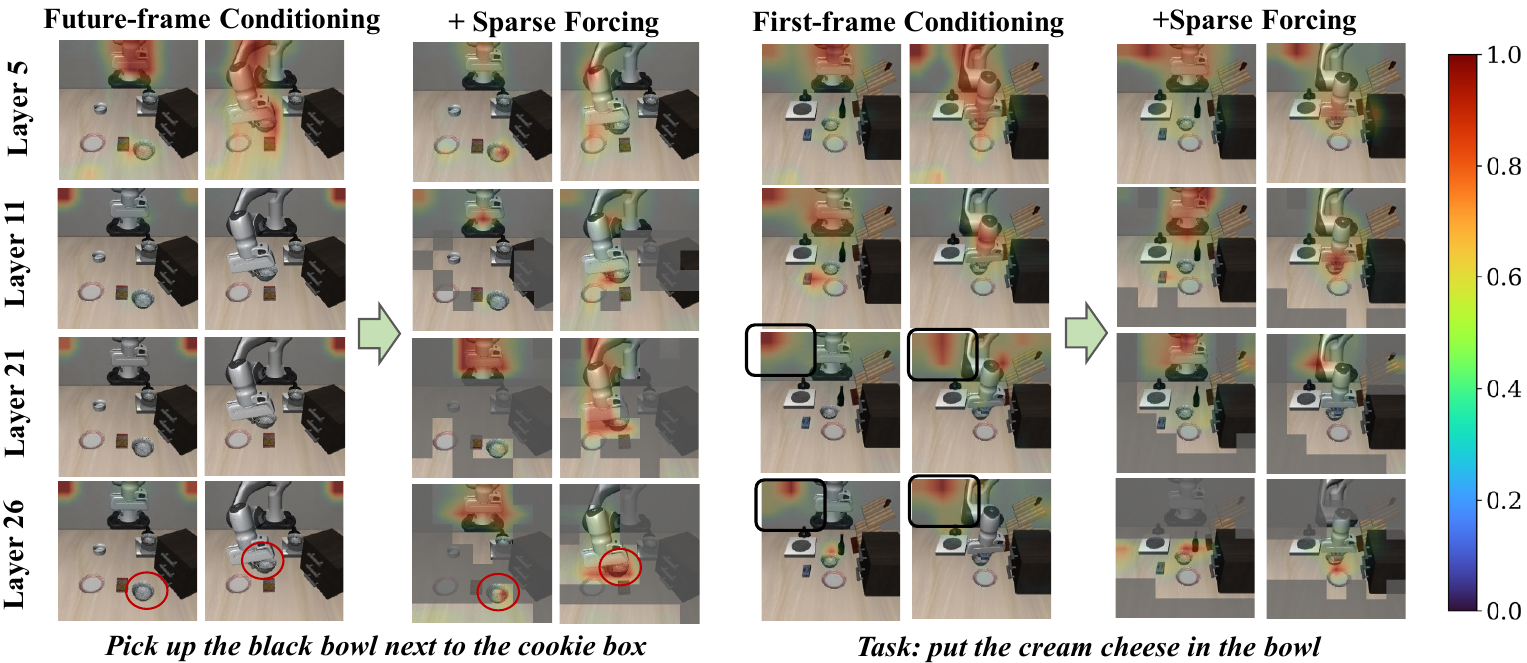} 
\caption{
\textbf{Action-to-world attention maps in dense WAMs.}
We visualize attention from the first 10 action tokens
(corresponding to the first 0.5 seconds) to visual tokens in two
representative dense WAM architectures: a first-frame conditioned
FastWAM~\citep{fastwam} model (Right) and a non-autoregressive
future-state conditioning variant following Lingbot-VA~\citep{lingbotVA}
(Left). Colors indicate relative attention within each panel.
Across layers and execution phases, deep action-to-world attention
often concentrates on similar salient static regions, such as the
robot base or table edges, rather than task-relevant objects or
contact regions.
}    
\label{fig:intro}
\end{figure}

To investigate this issue, we analyze action-to-world attention maps across representative first-frame and future-state WAMs. As shown in Figure~\ref{fig:intro}, the dense conditioning pathway exhibits two recurring structural limitations across architectures and task phases.  

\vspace{-1pt}
\begin{itemize}[leftmargin=1.0em, itemsep=0pt, parsep=0pt]
\item \textbf{Attention Homogenization across Depth and Time}. As illustrated in Figure~\ref{fig:intro}, the action-to-world attention patterns exhibit high consistency across the depth of the network. Across distinct deep layers in both WAMs, the models' focus remains remarkably similar, suggesting limited depth-wise differentiation in how visual context is aggregated. Furthermore, this structural similarity persists throughout the manipulation task execution process. Together, these observations indicate that under dense coupling, deep noisy action tokens often remain in a static, broad conditioning regime, motivating a mechanism that progressively refines their visual focus.

\item \textbf{``A-to-V attention sinks'' in Deep Layers}.
More critically, deep action tokens often do not concentrate on localized, task-relevant regions. Instead of consistently attending to instruction-specified objects, contact points, or goal locations, a substantial portion of action-to-world attention is repeatedly assigned to visually salient but task-agnostic regions, such as the empty background areas in Fig.~\ref{fig:intro}. We refer to these as ``action-to-visual (A-to-V) attention sinks'': visual tokens that repeatedly attract action attention across layers or task phases. Such sinks are not necessarily erroneous, as they may carry aggregated scene information after visual self-attention. However, sink-dominated conditioning provides limited spatial specificity for physical control, and can underemphasize the local object or contact cues that determine precise actions. This motivates a mechanism that preserves global context while promoting task-aligned visual focus.
\end{itemize}
These findings reveal that dense WAMs do not consistently develop adaptive visual focus. In common instantiations of WAMs, policies are trained with flow matching toward a supervised velocity target. Our key insight is that this structure naturally supports depth-adaptive visual focusing: \textit{deeper noisy action states lie closer in the residual computation path to the supervised velocity readout}. Since this readout determines the clean-action estimate, these deeper action states can provide stronger cues for selecting denoising-relevant visual tokens. Appendix~\ref{app:fm_depth_analysis} formalizes this intuition with a conditional flow-matching bound. This leads to the core question addressed in this work:
\vspace{-0.2em}
\begin{quote}
\centering
\itshape
Can we adapt action-to-world attention to action-relevant visual tokens by progressively enforcing sparsity along depth in action DiTs?
\end{quote}
\vspace{-0.4em}
To answer this question, we propose Progressive Sparse Forcing (PSF), an action-centric conditioning mechanism that reconfigures action-to-world attention inside action DiTs. PSF introduces two synergistic components. First, the Depth-Aware Action-World Router (DAAR) actively estimates visual-token relevance from the denoising action state along DiT depth. 
By integrating these routing scores into the main action-to-world attention logits, DAAR allows the original denoising loss to directly shape sparse visual-token routing.
Second, the Progressive Sparsity Schedule (PSS) orchestrates this mechanism by systematically shrinking the retained visual context as the network deepens. Together, PSF transforms dense visual-context aggregation into an end-to-end learned visual focusing process, requiring no external grounding labels or auxiliary reconstruction objectives.  Our core contributions are summarized as follows:
\begin{itemize}[leftmargin=1.2em, topsep=1pt, itemsep=3pt, parsep=0pt, partopsep=0pt]

\item We \textit{reveal a shared structural limitation of WAMs}: deep action-to-world attention becomes homogenized across layers and task phases, and frequently anchors on visually salient but task-agnostic regions rather than action-relevant physical cues.

\item We \textit{introduce Progressive Sparse Forcing} (PSF), a general action-to-world conditioning framework for action DiTs across WAM layouts. By progressively enforcing sparse action-to-world visibility through an end-to-end learned router, PSF converts dense visual aggregation into active visual focusing, enabling noisy action tokens to select denoising-relevant visual context.

\item We \textit{instantiate PSF across mainstream WAM layouts}, including first-frame and future-state conditioning, and validate it across \textit{indoor robotic manipulation and outdoor autonomous driving}. PSF improves closed-loop manipulation on LIBERO and substantially strengthens zero-shot spatial robustness on LIBERO-Plus. For end-to-end autonomous driving task, PSF consistently improves trajectory prediction across \textit{data scales from 4K to 100K clips}. Moreover, with only two action-denoising steps, DriveWAM+PSF \textit{achieves a $2.94\times$ speedup} over the default DriveWAM schedule while \textit{improving FDE@4s by 9.8\%}, and its sparse action-to-world pathway scales favorably under large visual contexts.
\end{itemize}

\section{Action-to-World Conditioning in WAMs}
\label{sec:setup}

We consider WAMs built on DiTs, where a sequence of noisy action tokens is iteratively refined into executable actions under visual conditioning. Let $A \in \mathbb{R}^{N_a \times D}$ denote action tokens and $V \in \mathbb{R}^{N_v \times D}$ denote visual tokens. The visual sequence can be partitioned as $V=[V_o,V_f]$, where $V_o$ denotes the observed visual state and $V_f$ denotes future visual tokens when available. 
Mainstream WAMs differ primarily in the candidate visual set exposed to the action DiTs: first-frame conditioned models~\citep{fastwam,ye2026gigaworld} use $V_c=V_o$, whereas future-state conditioned models use $V_c=V_o\cup V_f$. The future tokens $V_f$ can be provided as clean future states in an inverse-dynamics fashion~\citep{lingbotVA,mimic-idm}, or jointly denoised with actions in a joint-denoising fashion~\citep{dreamzero,Motus}.
Across these layouts, action prediction is grounded by an action-to-world attention pathway. At each DiT layer, action queries attend to visual keys and values under a base visibility mask $M_{\mathrm{dense}}$, which encodes the valid candidate tokens in $V_c$. This pathway is expressed as
\begin{equation}
\label{eq:dense_attn}
    \operatorname{Attn}_{\mathrm{dense}}(A,V_c)
    =
    \mathrm{Softmax}
    \left(
    \frac{(A W_Q)(V_c W_K)^\top}{\sqrt{d_k}}
    + M_{\mathrm{dense}}
    \right)
    (V_c W_V),
\end{equation}
where $M_{\mathrm{dense}} \in \mathbb{R}^{N_a \times |V_c|}$ is written as an additive mask for mathematical convenience, assigning $-\infty$ to invalid visual tokens. Efficient boolean or block-mask implementations are mathematically equivalent. In standard WAMs, this dense visibility pattern is reused across layers, leaving visual-context aggregation to the soft cross-attention weights alone. PSF modifies this shared conditioning pathway by replacing the static mask $M_{\mathrm{dense}}$ with a layer-dependent, action-conditioned sparse visibility mask $\mathcal{M}_l$. Unlike the dense mask, $\mathcal{M}_l$ is actively routed from the current action state and optimized through the primary denoising loss, allowing deep action layers to access a compact set of denoising-relevant visual tokens. 

\textbf{Preliminaries.}
Detailed preliminaries on DiTs, flow matching, and
first-frame/future-state WAM layouts are provided in
Appendix~\ref{app:preliminary}.
\section{Progressive Sparse Forcing}
\label{sec:method}
Here, we formalize Progressive Sparse Forcing (PSF), which sparsifies the fixed action-to-world conditioning $M_{\mathrm{dense}}$ in deep DiT layers via layer-dependent visibility masks $\mathcal{M}_l$. We first describe the design principle of this reconfiguration, then introduce the Depth-Aware Action-World Router (DAAR) and the Progressive Sparsity Schedule (PSS) that jointly construct $\mathcal{M}_l$. Finally, we discuss how the routing is trained end-to-end through the original action denoising objective.

\begin{figure}[t]
    \centering
    \includegraphics[width=1.0\textwidth]{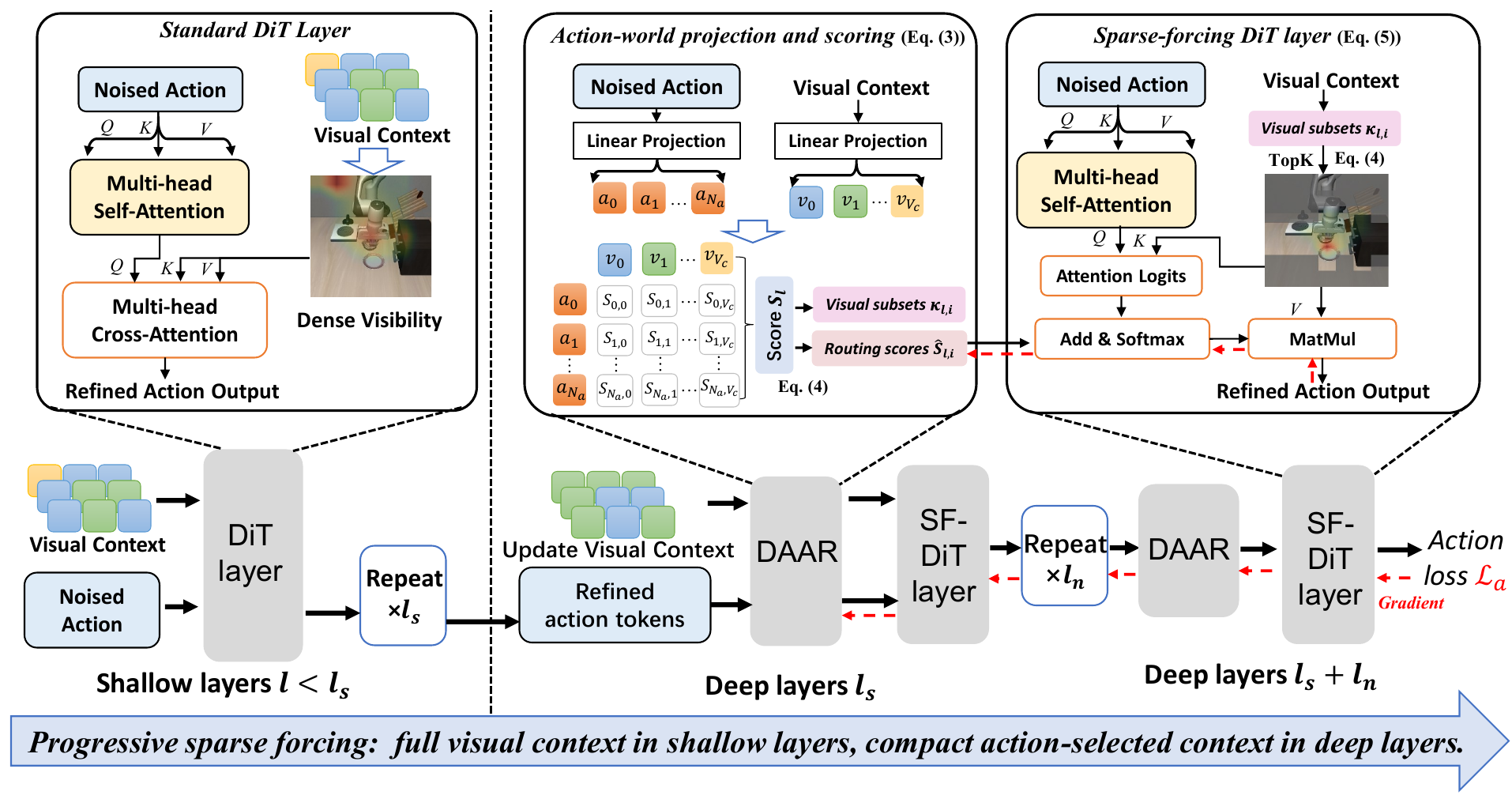}
    \caption{\textbf{Overview of Progressive Sparse Forcing.}
    Standard dense WAM layers expose the full visual context to action tokens. PSF keeps this dense visibility in shallow layers ($l<l_s$), and progressively sparsifies action-to-world attention in deeper layers. At sparsification boundaries, DAAR computes action-world relevance from current-layer features (Eq.~\ref{eq:daar_score}), gathers compact visual subsets, and injects selected routing scores into sparse-forcing attention logits (Eq.~\ref{eq:sparse_attn}). }
    \label{fig:methodology}
\end{figure}

\textbf{Design principle.}
PSF is motivated by a residual-path view of flow-matching action DiTs. \textit{Within one denoising forward pass, action states are refined through depth before the final velocity readout}. 
Thus, deeper action states are closer in the computation graph to the supervised readout that determines the clean-action estimate. 
Let $h_l$ be the action state at layer $l$ and let $P$ denote the final velocity readout applied diagnostically to $h_l$. Under the linear flow-matching path, the corresponding clean-action endpoint estimate is
$\hat x_{1,l}=x_t+(1-t)P(h_l)$. Under a Lipschitz readout and bounded residual updates $h_{k+1}=h_k+\Delta_k$, Appendix~\ref{app:fm_depth_analysis} shows the conditional bound
\begin{equation}
\label{eq:main_depth_bound}
\left(\mathbb{E}\!\left[\|\hat x_{1,l}-x_1\|^2\mid t\right]\right)^{1/2}
\le
(1-t)\left(\epsilon_t+L_P\sum_{k=l}^{L-1}d_{k,t}\right),
\end{equation}
where $\epsilon_t$ is the final velocity error and $d_{k,t}$ bounds the residual update at layer $k$. The decreasing residual-tail term motivates using deeper action states for selective visual routing, without guaranteeing monotonic prediction improvement across layers. PSF therefore retains broad visual access in shallow layers and progressively restricts action-to-world visibility in deeper layers. The resulting visual focusing behavior is evaluated both quantitatively and qualitatively in Sec.~\ref{sec:exps}.

\textbf{Depth-Aware Action-World Router (DAAR).}
As illustrated in Fig.~\ref{fig:methodology}, DAAR constructs the layer-wise sparse visibility pattern $\mathcal{M}_l$. At a sparsification layer $l$, it dynamically selects the subset of candidate visual tokens most relevant to each action token. To make routing aware of the current denoising state, DAAR uses the current-layer, timestep-modulated hidden states before attention. Let $h^a_{l,i}$ and $h^v_{l,j}$ denote those of action token $a_i$ and visual token $v_j\in V_c$, respectively.

\emph{Action-world projection and scoring.}
Motivated by token-level relevance estimation in vision-language alignment~\citep{radford2021learning}, DAAR scores how useful each visual token is for the current action denoising state. Rather than using a single similarity head, we adopt a lightweight multi-head routing design~\citep{liu2025deepseek}, allowing different heads to capture complementary action-world relations such as object identity, contact geometry, and goal regions. Specifically, DAAR first projects action and visual features into $H_r$ routing heads:
\[
    [q^1_{l,i},\dots,q^{H_r}_{l,i}] = h^a_{l,i}W_A^r,\quad
    [k^1_{l,j},\dots,k^{H_r}_{l,j}] = h^v_{l,j}W_V^r,\quad
    \omega_{l,i}=h^a_{l,i}W_\omega^r .
\]
It then computes the action-world relevance matrix $S_l\in\mathbb{R}^{N_a\times |V_c|}$ as
\begin{equation}
\label{eq:daar_score}
    S_{l,ij}
    =
    \log \sum_{h=1}^{H_r}
    \exp\left(
    \frac{
    \langle q^{h}_{l,i}, k^{h}_{l,j}\rangle
    }{\sqrt{d_r}}
    +
    \omega^{h}_{l,i}
    \right),
\end{equation}
where $q^{h}_{l,i},k^{h}_{l,j}\in\mathbb{R}^{d_r}$ are projected routing features, $\omega^{h}_{l,i}$ is an action-dependent head weight, and $W_A^r,W_V^r,W_\omega^r$ are learnable routing projections. The log-sum-exp aggregation acts as a soft head-wise vote, allowing each action token to adaptively emphasize the relevance heads most useful for its visual selection. Thus, $S_{l,ij}$ measures action-to-world relevance under the current denoising state.

\emph{Compact subset selection.}
At layer $l$, PSS assigns a retention ratio $r_l\in(0,1)$, which specifies the fraction of valid visual candidates retained for routing. To preserve the temporal and conditioning constraints of the original WAM layout, DAAR applies Top-$K$ selection only within the valid candidate set $\mathcal V_i=\{j\mid M_{\mathrm{dense},ij}\neq-\infty\}$ for each action token $a_i$:
\begin{equation}
\label{eq:topk_select}
    \mathcal K_{l,i}
    =
    \operatorname{TopK}_{j\in\mathcal V_i}
    \left(S_{l,ij}, N_{l,i}\right),
    \qquad
    \hat S_{l,i}=S_{l,i}[\mathcal K_{l,i}].
\end{equation}
Here, $N_{l,i}=\lfloor r_l|\mathcal V_i|\rfloor$ is the number of retained visual tokens, $\mathcal K_{l,i}$ denotes the selected visual token indices for action token $a_i$, and $\hat S_{l,i}$ denotes the corresponding selected routing scores. DAAR then gathers the compact key-value subset indexed by $\mathcal K_{l,i}$ for the subsequent sparse-forcing layer.

\textbf{Sparse-forcing DiT layer.}
The Top-$K$ indices $\mathcal K_{l,i}$ determine which visual tokens remain visible to action token $a_i$, but this discrete routing alone does not provide a continuous gradient path to guide the relevance computation in Eq.~\ref{eq:daar_score}. To let the sparse routing behavior be guided by the original denoising objective, PSF converts the original action-to-world attention into a sparse-forcing attention operation: it gathers only the selected visual hidden states and injects the corresponding DAAR relevance scores into the main action-to-world attention logits. Let $\hat H^v_{l,i}=h^v_{l,\mathcal K_{l,i}}$ denote the ordered selected visual hidden states for action token $a_i$. The sparse-forcing attention is
\begin{equation}
\label{eq:sparse_attn}
    \operatorname{Attn}_{\mathrm{PSF}}(a_i,V_c)
    =
    \mathrm{Softmax}
    \left(
    \frac{
    (h^a_{l,i}W_Q)(\hat H^v_{l,i}W_K)^\top
    }{\sqrt{d_k}}
    +
    \lambda \hat S_{l,i}
    \right)
    (\hat H^v_{l,i}W_V),
\end{equation}
where $W_Q,W_K,W_V$ are attention projections of backbone DiT and learnable $\lambda$ controls the forcing strength. Gradients from the denoising loss reach DAAR via $\hat S_{l,i}$. With at most $K$ tokens per action, the attention cost drops from $\mathcal{O}(N_a|V_c|)$ to $\mathcal{O}(N_aK)$.

\textbf{Progressive Sparsity Schedule (PSS).}
While DAAR defines how to route visual tokens at an activated layer, PSS specifies \textit{when} routing is activated and \textit{how} the retained visual context shrinks with depth. Let $\mathcal B=\{b_1,\dots,b_m\}$ denote the sparsification boundaries after the dense shallow stage ($b_1=l_s$), and let $1>\rho_1>\cdots>\rho_m>0$ be their target retention ratios. During the forward pass, when the network reaches boundary $b_k$, DAAR is activated with retention ratio $\rho_k$ to compute the selected indices $\mathcal K_{b_k,i}$ and routing scores $\hat S_{b_k,i}$ for each action token according to Eqs.~\ref{eq:daar_score} and~\ref{eq:topk_select}. This sparse configuration is then reused until the next boundary. For any layer $l\in[b_k,b_{k+1})$, PSS sets
\begin{equation}
\label{eq:pss}
    r_l=\rho_k,\qquad
    \mathcal K_{l,i}=\mathcal K_{b_k,i},\qquad
    \hat S_{l,i}=\hat S_{b_k,i}.
\end{equation}
This interval-wise persistence avoids unstable layer-by-layer re-selection and allows action representations to integrate the selected visual context over multiple DiT blocks. The monotonic decay of $\rho_k$ implements progressive sparse forcing: earlier sparse stages retain broader visual context, while deeper stages restrict $\mathcal M_l$ to increasingly compact visual context. Thus, later action layers must operate under progressively tighter visual visibility, enforcing DAAR to retain evidence most relevant to action prediction. The full forward pass is summarized in Algorithm~\ref{alg:psf_forward} in Appendix~\ref{app:psf_algorithm}.

\textbf{End-to-end training.}
PSF is trained with the original WAM objective in a standard end-to-end fashion, without any auxiliary routing loss:
\begin{equation}
\label{eq:wam_loss}
    \mathcal{L}_{\mathrm{WAM}}
    =
    \mathcal{L}_{a}
    +
    \beta_v \mathcal{L}_{v},
\end{equation}
where $\mathcal{L}_{a}$ and $\mathcal{L}_{v}$ denote action and video denoising losses, and $\beta_v$ follows the baseline WAM. Since the selected routing scores are injected into Eq.~\ref{eq:sparse_attn}, DAAR lies on the original computation graph and is optimized end-to-end by the same denoising signal. In this way, the original objective drives sparse forcing under progressively restricted visual visibility, without any auxiliary supervision.

\textbf{Instantiation across WAM layouts.}
PSF is a general action-DiT reconfiguration that can be integrated across different WAMs through their shared action-to-world attention pathway. Across all cases, PSF preserves the backbone, training hyperparameters, and original visual layout of the dense baseline, including temporal or causal visibility constraints. Details are provided in Appendix~\ref{app:method_details}.

\section{Experiments}
\label{sec:exps}

\subsection{Experimental Setup}
\label{sec:exp_setup}

\textbf{Baselines and integration.}
We evaluate PSF on representative WAM layouts. For robotic manipulation, we follow the FastWAM codebase~\citep{fastwam} and instantiate all baselines with a pretrained Wan2.2-5B~\citep{wan22} DiT backbone. Specifically, FastWAM serves as the first-frame conditioned baseline; IDM-WAM is implemented as a non-autoregressive inverse-dynamics variant following the Lingbot-VA architectural design~\citep{lingbotVA}; and JD-WAM is implemented as a joint video-action denoising variant following the DreamZero-style coupled denoising design~\citep{dreamzero}. 
For autonomous driving, we adopt DriveWAM as a strong IDM-style baseline. In all cases, the WAM layout, denoising/noising strategy (e.g., asymmetric schedules~\citep{dreamzero} or future-state noising~\citep{lingbotVA}), training objective, and hyperparameters are kept identical to the corresponding baseline. Detailed configurations are provided in Appendix~\ref{app:exp_configs}.

\textbf{Domains and protocols.}
For robotic manipulation, we evaluate closed-loop execution on LIBERO~\citep{liu2023libero} and out-of-distribution (OOD) test on LIBERO-Plus~\citep{libero_plus}. 
For the main manipulation comparisons, each baseline and its PSF
variant are independently trained with three seeds.
We report mean success rates and standard deviations across
training runs and evaluate the same checkpoints on LIBERO-Plus
without additional training or adaptation.
For autonomous driving, we evaluate trajectory planning on the 1,700-hour PhysicalAI-Autonomous-Vehicles dataset~\citep{wang2025alpamayo}, using 4K, 20K, and 100K training clips and reporting ADE/FDE (Average/Final Displacement Error) at 3s and 4s horizons.

\textbf{Evaluation Topics}. With the above baselines, our evaluation is organized around four questions:
\par\vspace{0.4em}
\begin{center}
\small
\renewcommand{\arraystretch}{1.05}
\begin{tabular}{@{}ll@{}}
\textit{\textbf{Q1. Generality}.} & Does PSF improve action prediction across WAM layouts and domains? \\
\textit{\textbf{Q2. Action Grounding}.} & Does PSF help action denoising focus on useful visual context? \\
\textit{\textbf{Q3. OOD Robustness}.} & Does PSF compromise zero-shot spatial robustness under OOD shifts? \\
\textit{\textbf{Q4. Ablation} \& \textbf{efficiency}.} &  Which designs drive the gains, and how does sparsity affect inference cost? \\
\end{tabular}
\end{center}
\vspace{0.2em}

\subsection{Experimental Results}
\textbf{Answer 1}: \textbf{\textit{PSF generalizes across WAM layouts and domains}}.\\
\textbf{Robot Manipulation}.
Table~\ref{tab:libero_main} reports mean success rates and standard deviations across three independent training runs. PSF improves overall mean closed-loop success by 0.4, 0.4, and 1.0 percentage points for IDM-WAM, JD-WAM, and FastWAM, respectively. These gains are obtained without changing the backbone or training hyperparameters, indicating that reconfiguring action-to-world attention improves policy execution even on strong baselines. The Long-suite gains for JD-WAM (96.1\% to 97.5\%) and FastWAM (92.9\% to 95.0\%) further support the benefit of learned sparse conditioning for multi-stage manipulation.
\\
\textbf{Autonomous driving.}
We next test whether the same reconfiguration scales to real-world autonomous driving. Table~\ref{tab:driving_combined} reports trajectory planning results on the PhysicalAI-Autonomous-Vehicles dataset. Following the DriveWAM protocol, we use its released 4K, 20K, and 100K training splits and the same evaluation setting. PSF improves trajectory prediction accuracy at both 3s and 4s horizons. The gains also persist across all three data scales, suggesting that our action-conditioned sparse forcing remains beneficial as the amount of training data increases from 4K to 100K clips.
\begin{table}[!t]
\centering
\caption{
\textbf{Closed-loop manipulation success rates (\%) on LIBERO.}
$^{\dagger}$ denotes our reproduced baseline.
Our baseline and PSF results are reported as mean with
$\pm$ SD in subscripts across three independent training runs
under matched settings; other methods retain their published scores.
Bold denotes the higher mean within each baseline/PSF pair,
including ties.
}
\label{tab:libero_main}

\setlength{\tabcolsep}{5pt}
\renewcommand{\arraystretch}{1.08}
\resizebox{0.78\textwidth}{!}{%
\begin{tabular}{lccccc}
\toprule
\textbf{Method}
& \textbf{Spatial}
& \textbf{Object}
& \textbf{Goal}
& \textbf{Long}
& \textbf{Overall} \\
\midrule

$\pi_{0.5}$~\citep{intelligence2025pi05}
& 98.8 & 98.2 & 98.0 & 92.4 & 96.9 \\

Motus~\citep{Motus}
& 96.8 & 99.8 & 96.6 & 97.6 & 97.7 \\

Abot-M0~\citep{yang2026abot}
& 98.8 & 99.8 & 99.0 & 96.6 & 98.6 \\

\midrule
\multicolumn{6}{l}{
\textit{Future-state conditioning (inverse dynamics / joint denoising)}
} \\

IDM-WAM$^{\dagger}$
& $98.8_{\pm 0.5}$
& $98.1_{\pm 0.5}$
& $97.7_{\pm 0.3}$
& $97.7_{\pm 0.5}$
& $98.1_{\pm 0.4}$ \\

\rowcolor{gray!15}
IDM-WAM + PSF
& $\mathbf{99.1}_{\pm 0.3}$
& $\mathbf{98.7}_{\pm 0.1}$
& $\mathbf{98.3}_{\pm 0.5}$
& $\mathbf{97.9}_{\pm 0.4}$
& $\mathbf{98.5}_{\pm 0.2}$ \\

JD-WAM$^{\dagger}$
& $\mathbf{99.2}_{\pm 0.3}$
& $\mathbf{99.7}_{\pm 0.3}$
& $98.2_{\pm 0.2}$
& $96.1_{\pm 0.6}$
& $98.3_{\pm 0.2}$ \\

\rowcolor{gray!15}
JD-WAM + PSF
& $99.0_{\pm 0.4}$
& $\mathbf{99.7}_{\pm 0.3}$
& $\mathbf{98.5}_{\pm 0.5}$
& $\mathbf{97.5}_{\pm 0.3}$
& $\mathbf{98.7}_{\pm 0.1}$ \\

\midrule
\multicolumn{6}{l}{\textit{First-frame conditioning}} \\

FastWAM$^{\dagger}$
& $95.7_{\pm 0.9}$
& $99.4_{\pm 0.5}$
& $97.1_{\pm 0.8}$
& $92.9_{\pm 0.8}$
& $96.3_{\pm 0.7}$ \\

\rowcolor{gray!15}
FastWAM + PSF
& $\mathbf{96.9}_{\pm 0.2}$
& $\mathbf{99.7}_{\pm 0.4}$
& $\mathbf{97.8}_{\pm 0.5}$
& $\mathbf{95.0}_{\pm 1.2}$
& $\mathbf{97.3}_{\pm 0.6}$ \\

\bottomrule
\end{tabular}%
}
\end{table}

\begin{table}[t]
\centering
\caption{\textbf{Autonomous driving performance on PhysicalAI-Autonomous-Vehicles.}
\textbf{Left:} 3s and 4s trajectory prediction on the 100K split. The suffix \texttt{-b} denotes the configuration with the best overall performance across the evaluated horizons and metrics. Published baselines are included for context~\citep{bartoccioni2025vavim,wang2025alpamayo}.
\textbf{Right:} 4s trajectory prediction across 4K, 20K, and 100K training clips. lower is better.}
\label{tab:driving_combined}
\begin{minipage}[t]{0.51\textwidth}
    \centering
    \vspace{0pt}
    \resizebox{\linewidth}{!}{%
    \begin{tabular}{lcccc}
    \toprule
    \multirow{2}{*}{\textbf{Method}} & \multicolumn{2}{c}{\textbf{3s Horizon}} & \multicolumn{2}{c}{\textbf{4s Horizon}} \\
    \cmidrule(lr){2-3} \cmidrule(lr){4-5}
     & \textbf{ADE} & \textbf{FDE} & \textbf{ADE} & \textbf{FDE}\\
    \midrule
    VaVAM & 2.31 & 4.32 & - & - \\
    Alpamayo-1.5 & 0.80 & 2.31 & 1.44 & 4.18 \\
    \midrule 
    DriveWAM$^{\dagger}$ & 0.48 & 1.35 & 0.84 & 2.48 \\
    \rowcolor{gray!15} +PSF & \textbf{0.44}$_{\textcolor{teal}{-8.3\%}}$  & \textbf{1.29}$_{\textcolor{teal}{-4.4\%}}$  & \textbf{0.79}$_{\textcolor{teal}{-6.0\%}}$  & \textbf{2.39}$_{\textcolor{teal}{-3.6\%}}$  \\
     \midrule 
    DriveWAM\texttt{-b}$^{\dagger}$ & 0.48 & 1.31 & 0.83 & 2.38 \\
    \rowcolor{gray!15} +PSF\texttt{-b}& \textbf{0.44}$_{\textcolor{teal}{-8.3\%}}$  & \textbf{1.22}$_{\textcolor{teal}{-6.9\%}}$  & \textbf{0.76}$_{\textcolor{teal}{-8.4\%}}$  & \textbf{2.21}$_{\textcolor{teal}{-7.1\%}}$  \\
    \bottomrule
    \end{tabular}%
    }
\end{minipage}\hfill
\begin{minipage}[t]{0.46\textwidth}
    \centering
    \vspace{0pt}
    \resizebox{\linewidth}{!}{%
    \begin{tabular}{clcc}
    \toprule
    \textbf{Data Size} & \textbf{Method} & \textbf{ADE@4s} & \textbf{FDE@4s}  \\
    \midrule
    \multirow{2}{*}{4k} & DriveWAM$^{\dagger}$ & 1.01 & 2.95 \\
    & \cellcolor{gray!15}+PSF & \cellcolor{gray!15}\textbf{0.95}$_{\textcolor{teal}{-5.9\%}}$ & \cellcolor{gray!15}\textbf{2.69}$_{\textcolor{teal}{-8.8\%}}$ \\
    \midrule
    \multirow{2}{*}{20k} & DriveWAM$^{\dagger}$ & 0.94 & 2.65 \\
    & \cellcolor{gray!15}+PSF & \cellcolor{gray!15}\textbf{0.89}$_{\textcolor{teal}{-5.3\%}}$ & \cellcolor{gray!15}\textbf{2.42}$_{\textcolor{teal}{-8.6\%}}$ \\
    \midrule
    \multirow{2}{*}{100k} & DriveWAM$^{\dagger}$ & 0.84 & 2.48 \\
    & \cellcolor{gray!15}+PSF & \cellcolor{gray!15}\textbf{0.79}$_{\textcolor{teal}{-6.0\%}}$ & \cellcolor{gray!15}\textbf{2.39}$_{\textcolor{teal}{-3.6\%}}$ \\
    \bottomrule
    \end{tabular}%
    }
\end{minipage}
\end{table}
\FloatBarrier

\begin{figure}[t]
    \centering
    \includegraphics[width=0.9\textwidth]{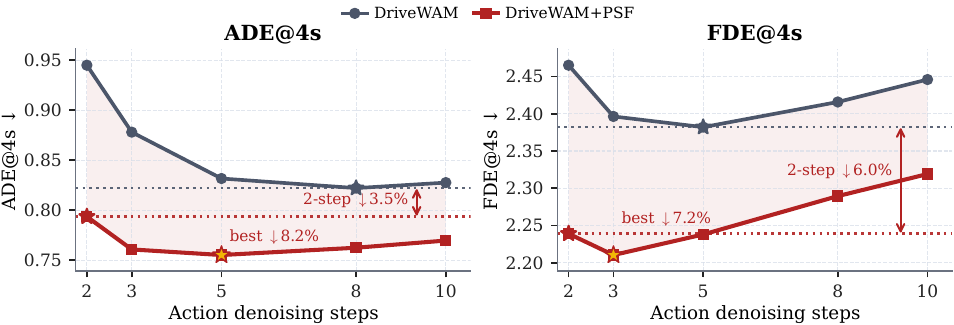}
    \caption{\textbf{Action denoising-step efficiency on PhysicalAI-Autonomous-Vehicles.}
    We vary the action-denoising budget at inference from 10 to 2 steps. PSF reaches strong 4s trajectory prediction accuracy with substantially fewer action steps.}
    \label{fig:denoise_budget}
\end{figure}

\begin{figure}[!t]
    \centering
    \includegraphics[width=0.95\textwidth]{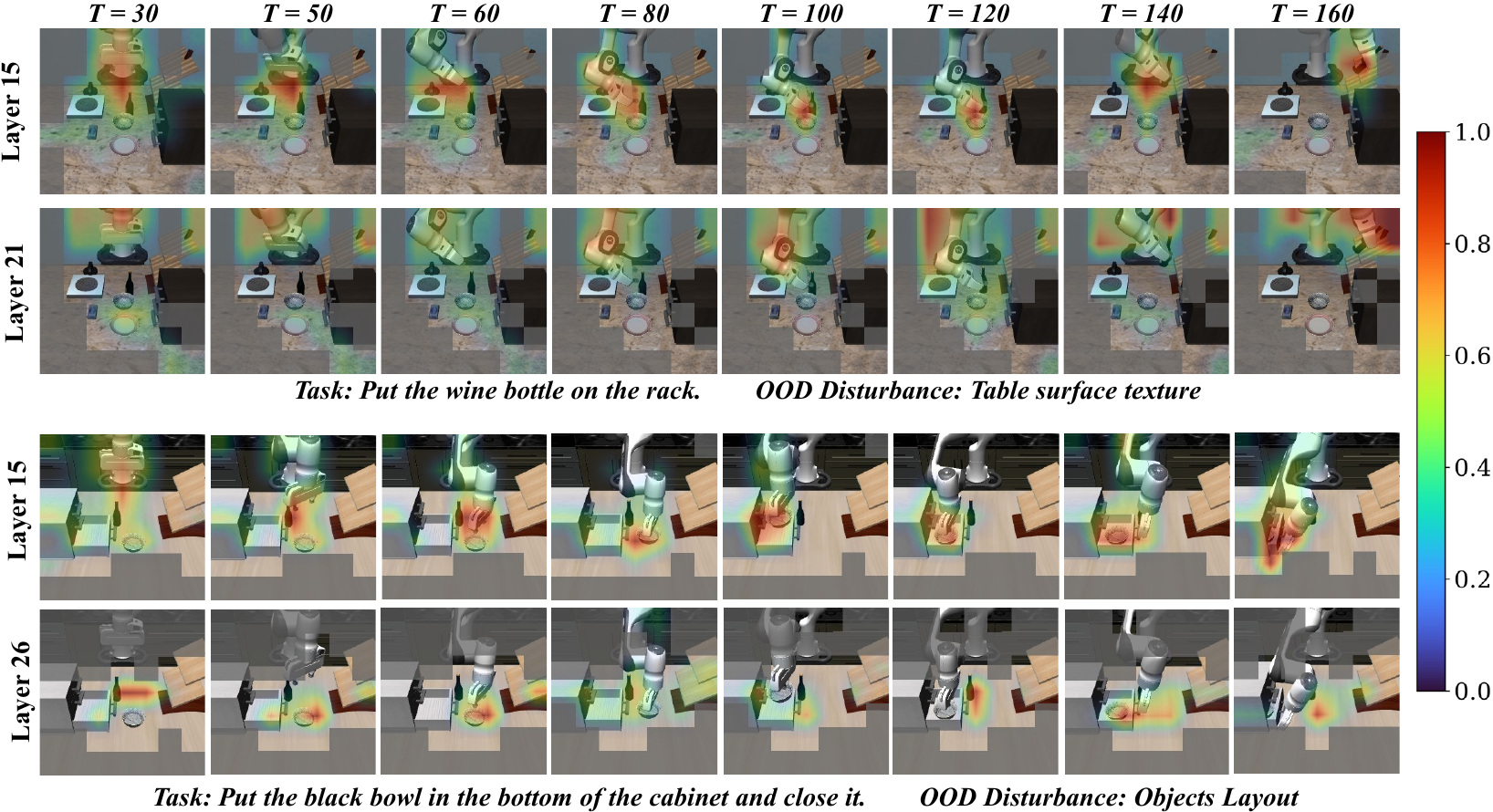}
    \caption{
    \textbf{Qualitative PSF visual conditioning.}
    Action-to-visual attention maps across manipulation rollouts.
    Heatmap colors indicate relative attention within each panel 
    and the \graygrids{} denote tokens excluded by the router.
    The visualization procedure is detailed in
    Appendix~\ref{app:attention-vis}.
    }
    \label{fig:psf_grounding}
\end{figure}

\textbf{Answer 2:
\textit{PSF makes visual conditioning more effective for action denoising}}\\
The default DriveWAM and +PSF results in
Table~\ref{tab:driving_combined} use 10 action and 3 video
denoising steps. For the selected reduced-step configurations,
DriveWAM\texttt{-b} uses one video and five action steps,
while +PSF\texttt{-b} uses one video and three action steps.
To examine the effectiveness of visual conditioning, we test
whether PSF maintains strong action prediction with fewer
action-DiT denoising steps, reducing the number of opportunities
to refine actions using visual context.
\begin{table}[t]
\centering
\caption{
\textbf{Accuracy and latency under different
denoising budgets.}
$(v,a)$ following each setting name specify the video-
and action-denoising steps, respectively.
}
\label{tab:reduced_step_latency}
\vspace{0.2em}
\setlength{\tabcolsep}{6pt}
\begin{tabular}{lccc}
\toprule
\textbf{Setting}
& \textbf{Latency (ms)$\downarrow$}
& \textbf{ADE@4s$\downarrow$}
& \textbf{FDE@4s$\downarrow$} \\
\midrule
DriveWAM $(3,10)$
& 1285.6 & 0.844 & 2.483 \\

DriveWAM $(1,2)$
& \textbf{409.1} & 0.945 & 2.465 \\

DriveWAM $(1,5)$
& 936.9 & 0.832 & 2.382 \\

\rowcolor{gray!15}
+PSF $(1,2)$
& 436.7 & 0.793 & 2.239 \\

\rowcolor{gray!15}
+PSF $(1,3)$
& 573.1 & \textbf{0.761} & \textbf{2.211} \\
\bottomrule
\end{tabular}
\vspace{-0.5em}
\end{table}
\textbf{Quantitative: fewer video denoising steps.}
We first ablate the inference-time video-denoising budget in
Appendix~\ref{app:add_aba_eva}.
With 10 action-denoising steps, reducing video denoising from
3 steps to 1 slightly improves the dense baseline
(FDE@4s: 2.48 to 2.45), with a larger improvement for PSF
(2.39 to 2.32). 
These results show that additional video-denoising steps do not
necessarily improve action prediction in this setting.
We therefore fix the video-denoising budget to one step
for the action-step analysis below.\\
\textbf{Quantitative: fewer action denoising steps.}
Figure~\ref{fig:denoise_budget} varies the action-denoising budget
from 10 to 2 steps.
At the matched two-step setting, PSF reduces ADE@4s from
0.945 to 0.793 and FDE@4s from 2.465 to 2.239,
with a latency increase from 409.1 to 436.7 ms.
Notably, two-step PSF also outperforms the five-step dense
configuration on both metrics while reducing latency from
936.9 to 436.7 ms, a \(2.15\times\) speedup.
Compared with the default DriveWAM configuration, it achieves
a \(2.94\times\) speedup and approximately 9.8\% lower FDE@4s.
Using three action-denoising steps further reduces PSF's
FDE@4s to 2.211.
\textbf{Together}, these results show that PSF \textit{achieves better action
        prediction with fewer action-DiT forward passes}, despite having
fewer opportunities to refine actions using visual context.
This supports that PSF makes visual
conditioning more effective for action denoising.
We further examine this interpretation through attention
visualizations and matched visual-feature interventions.\\
\textbf{Qualitative: visual conditioning analysis.}
We visualize PSF attention maps across manipulation rollouts
to examine how visual conditioning evolves during execution.
As shown in Fig.~\ref{fig:psf_grounding}, the displayed attention
patterns follow task-relevant objects, interaction regions,
and goal areas, including under texture disturbances.
This supports our interpretation that PSF induces
action-aligned visual focus without auxiliary supervision.
Since attention weights describe how visual features are
weighted rather than how their removal or corruption affects
actions, we further test their behavioral relevance through
the controlled intervention below.
Visualization details and additional examples are provided
in Appendix~\ref{app:attention-vis}.\\
\noindent
\textbf{Controlled intervention on visual features.}
We evaluate FastWAM baseline with our PSF on several in-domain LIBERO sequences,
applying matched Gaussian perturbations to selected or unselected
tokens at the same feature location and rerunning inference,
including routing.
With 10 perturbed tokens and noise standard deviation equal to
the clean-feature RMS, selected-token perturbations increase
action L1 error by 16.55\%, compared with 1.19\% for unselected tokens.
Selected-token perturbations produce larger error increases
across both tested token counts and all three noise levels,
providing behavioral evidence that action prediction relies
more strongly on router-selected visual information.
The full evaluation protocol and results are provided in
Appendix~\ref{app:visual_intervention}.

\begin{table}[t]
\centering
\caption{
\textbf{Zero-shot robustness on the full LIBERO-Plus benchmark.}
We report success rates (\%) over 10,030 evaluation episodes
per checkpoint across seven perturbation axes.
Our results are reported as mean with $\pm$ SD in subscripts
across three independent training runs;
External baseline results are taken from~\citet{libero_plus}.
Bold denotes the higher mean within each baseline/PSF pair.
}
\label{tab:libero_spatial}
\setlength{\tabcolsep}{4pt}
\renewcommand{\arraystretch}{1.08}
\resizebox{\textwidth}{!}{%
\begin{tabular}{lcccccccc}
\toprule
\textbf{Method}
& \textbf{Background}
& \textbf{Camera}
& \textbf{Language}
& \textbf{Lighting}
& \textbf{Layout}
& \textbf{Init States}
& \textbf{Sensor}
& \textbf{Overall} \\
\midrule

$\pi_0$~\citep{black2024pi_0}
& 81.4 & 13.8 & 58.8 & 85.0
& 68.9 & 6.0 & 79.0 & 53.6 \\

$\pi_0$-Fast~\citep{pifast}
& 73.2 & 65.1 & 61.0 & 73.2
& 68.8 & 21.6 & 74.4 & 61.6 \\

\midrule
\multicolumn{9}{l}{
\textit{Future-state conditioning (joint denoising/inverse dynamics)}
} \\

JD-WAM
& $54.6_{\pm 2.0}$
& $38.0_{\pm 1.2}$
& $\mathbf{92.5}_{\pm 1.2}$
& $93.4_{\pm 1.5}$
& $76.2_{\pm 4.5}$
& $\mathbf{65.2}_{\pm 1.7}$
& $48.8_{\pm 1.9}$
& $66.2_{\pm 1.4}$ \\

\rowcolor{gray!15}
JD-WAM + PSF
& $\mathbf{55.1}_{\pm 3.1}$
& $\mathbf{39.5}_{\pm 1.0}$
& $92.2_{\pm 0.2}$
& $\mathbf{93.7}_{\pm 0.8}$
& $\mathbf{78.4}_{\pm 1.3}$
& $64.3_{\pm 1.2}$
& $\mathbf{49.0}_{\pm 2.0}$
& $\mathbf{66.7}_{\pm 1.1}$ \\

IDM-WAM
& $54.6_{\pm 1.0}$
& $36.2_{\pm 0.9}$
& $91.9_{\pm 0.8}$
& $89.7_{\pm 1.2}$
& $77.1_{\pm 1.4}$
& $\mathbf{63.8}_{\pm 0.7}$
& $\mathbf{57.6}_{\pm 0.5}$
& $66.7_{\pm 0.3}$ \\

\rowcolor{gray!15}
IDM-WAM + PSF
& $\mathbf{57.4}_{\pm 2.3}$
& $\mathbf{40.7}_{\pm 2.0}$
& $\mathbf{92.3}_{\pm 0.9}$
& $\mathbf{91.4}_{\pm 0.6}$
& $\mathbf{79.9}_{\pm 0.2}$
& $62.2_{\pm 1.5}$
& $56.8_{\pm 0.2}$
& $\mathbf{68.0}_{\pm 0.3}$ \\

\midrule
\multicolumn{9}{l}{\textit{First-frame conditioning}} \\

FastWAM
& $51.1_{\pm 5.5}$
& $18.3_{\pm 2.0}$
& $70.0_{\pm 0.6}$
& $84.8_{\pm 1.5}$
& $63.6_{\pm 0.9}$
& $45.8_{\pm 1.7}$
& $36.9_{\pm 6.4}$
& $51.4_{\pm 1.9}$ \\

\rowcolor{gray!15}
FastWAM + PSF
& $\mathbf{54.7}_{\pm 2.3}$
& $\mathbf{35.9}_{\pm 3.8}$
& $\mathbf{74.7}_{\pm 2.3}$
& $\mathbf{87.9}_{\pm 0.6}$
& $\mathbf{68.3}_{\pm 2.1}$
& $\mathbf{48.1}_{\pm 5.9}$
& $\mathbf{50.7}_{\pm 3.4}$
& $\mathbf{58.9}_{\pm 2.8}$ \\

\bottomrule
\end{tabular}%
}
\end{table}

\begin{table}[t]
\centering
\caption{
\textbf{Schedule and component ablations of PSF.} For efficient ablations, both panels report results using the same single training seed.
\textbf{Left:} Routing-stage ablation on LIBERO under the same training budget.
\textbf{Right:} Controlled comparisons on LIBERO and zero-shot LIBERO-Plus.
Prog.\ and Bias denote progressive sparsity and learned router-score bias.
In the right panel, sparse variants share routing boundaries; random and attention-based
selection follow PSF's retention schedule.
Const.\ uses the same learned router with 65\% retention at each stage,
approximately matching PSF's total retained-token budget.
All variants use matched training settings and denoising budgets.
}
\label{tab:ablation_efficiency}
\vspace{0.3em}
\begin{minipage}[t]{0.43\textwidth}
    \centering
    \vspace{0pt}
    \resizebox{\linewidth}{!}{%
    \begin{tabular}{lccc}
    \toprule
    \textbf{Variant}
    & \textbf{Goal}
    & \textbf{Long}
    & \textbf{Overall} \\
    \midrule
    Dense baseline & 97.6 & 92.8 & 96.6 \\
    1-stage DAAR   & 96.4 & 93.4 & 96.7 \\
    2-stage PSS    & 97.6 & 94.0 & 97.4 \\
    \rowcolor{gray!15}
    3-stage PSS
    & \textbf{98.0}
    & \textbf{95.4}
    & \textbf{97.6} \\
    5-stage PSS    & 97.0 & 94.2 & 97.2 \\
    \bottomrule
    \end{tabular}%
    }
\end{minipage}
\hfill
\begin{minipage}[t]{0.55\textwidth}
    \centering
    \vspace{0pt}
    \resizebox{\linewidth}{!}{%
    \begin{tabular}{lcccc}
    \toprule
    \textbf{Variant}
    & \textbf{Prog.}
    & \textbf{Bias}
    & \textbf{LIBERO}
    & \textbf{LIBERO-Plus} \\
    \midrule
    Dense baseline
    & -- & -- & 96.6 & 53.2 \\

    Dense + bias
    & -- & $\checkmark$ & 97.3 & 53.7 \\

    Random Top-$K$
    & $\checkmark$ & -- & \textbf{97.6} & 54.1 \\

    Attention Top-$K$
    & $\checkmark$ & -- & 96.0 & 51.6 \\

    Const.\ sparsity
    & -- & $\checkmark$ & 96.7 & 52.7 \\

    \rowcolor{gray!15}
    PSF
    & $\checkmark$ & $\checkmark$
    & \textbf{97.6} & \textbf{62.4} \\
    \bottomrule
    \end{tabular}%
    }
\end{minipage}

\vspace{-0.5em}
\end{table}

\textbf{Answer 3:
\textit{PSF improves overall zero-shot robustness across WAM layouts}}\\
\textbf{Zero-shot robustness.}
We evaluate whether restricting visual visibility compromises
zero-shot generalization.
Table~\ref{tab:libero_spatial} reports mean success rates
on the full LIBERO-Plus benchmark across seven
perturbation axes.
PSF improves overall mean success by 7.5, 1.3, and 0.5 percentage
points for FastWAM, IDM-WAM, and JD-WAM, respectively.
Notably, PSF consistently improves mean success under camera-viewpoint
and object-layout perturbations across all three layouts, with
particularly pronounced gains for FastWAM (+17.6/+4.7 points),
followed by IDM-WAM (+4.5/+2.8) and JD-WAM (+1.5/+2.2). These gains under spatial perturbations lend empirical support to our
design of calibrating action-to-visual conditioning through the original
denoising objective.

\textbf{Answer 4:
\textit{Ablations support the key PSF designs, and sparsity
improves inference scaling}}\\
\textbf{Ablation of the progressive schedule.}
Table~\ref{tab:ablation_efficiency} (Left) compares routing-stage
configurations on FastWAM.
A single routing stage already improves Long-suite and overall
success over the dense baseline.
The three-stage schedule achieves the highest scores among the
tested configurations, while increasing to five stages provides
no further benefit. Detailed routing configurations and hyperparameters are provided
in Appendix~\ref{app:model_configs}.\\
\noindent
\textbf{Controlled component ablations.}
Table~\ref{tab:ablation_efficiency} (Right) separates the effects
of score bias, token selection, and the progressive schedule.
Dense router bias improves LIBERO success but yields only
a limited LIBERO-Plus
\begin{wraptable}[9]{r}{0.38\textwidth}
\centering
\vspace{-0.2em}
\caption{
\textbf{Inference scaling with visual-context size.}
Action-only latency and GFLOPs.
}
\label{tab:inference_efficiency}
\vspace{-0.4em}
\renewcommand{\arraystretch}{0.9}
\setlength{\tabcolsep}{2.5pt}
\resizebox{\linewidth}{!}{%
\begin{tabular}{lcccc}
\toprule
\multirow{2}{*}{
\shortstack{\textbf{Resolution}\\\textbf{$\times$ Views}}
}
& \multicolumn{2}{c}{\textbf{Forward p50 (ms)}}
& \multirow{2}{*}{\textbf{Speedup}}
& \multirow{2}{*}{
\shortstack{\textbf{GFLOPs}\\\textbf{saved}}
} \\
\cmidrule(lr){2-3}
& \textbf{DriveWAM} & \textbf{+PSF} & & \\
\midrule
$480\mathrm{p} \times 1$
& 96.7 & 106.8 & $0.91\times$ & 17.5 \\

\rowcolor{gray!15}
$1080\mathrm{p} \times 1$
& 135.1 & 119.3 & $1.13\times$ & 41.4 \\

\rowcolor{gray!15}
$720\mathrm{p} \times 3$
& 145.4 & 122.5 & $1.19\times$ & 55.2 \\

\rowcolor{gray!15}
$1440\mathrm{p} \times 1$
& 184.5 & 129.9 & $\mathbf{1.42}\times$ & \textbf{73.6} \\
\bottomrule
\end{tabular}%
}
\end{wraptable}
gain (53.2\% to 53.7\%), indicating that
additional reweighting alone does
not explain PSF's OOD benefit.
Under the same progressive schedule, random selection matches
PSF's in-domain score but reaches only 54.1\% on LIBERO-Plus,
while backbone-attention selection reaches 51.6\%.
With the learned router and score bias retained, constant sparsity
achieves 52.7\% at an approximately matched token budget,
compared with PSF's 62.4\%.
Together, these controls support the combination of
progressively restricted visibility and learned routing.

\textbf{Inference efficiency.}
PSF offers two complementary efficiency benefits.
\textbf{First}, PSF achieves strong action prediction with fewer
denoising steps. As shown in Table~\ref{tab:reduced_step_latency},
PSF with one video and two
action steps achieves a
\(2.94\times\) speedup over default DriveWAM
(three video and ten action steps), improving FDE@4s by 9.8\%.
\textbf{Second}, PSF provides favorable computational scaling
as high-resolution or multi-view inputs increase the visual
token count.
Sparse action-to-world attention scales as
\(\mathcal{O}(N_aK)\), compared with
\(\mathcal{O}(N_a|V_c|)\) for dense aggregation,
although routing and selection introduce overhead.
Table~\ref{tab:inference_efficiency} reports the fixed-forward
comparison: PSF reduces GFLOPs in all tested settings and reaches
a \(1.42\times\) speedup with 73.6 fewer GFLOPs.
At single-view 480p, the attention savings do not offset
the added operations, increasing latency from 96.7 to 106.8 ms.
At larger visual contexts, these savings outweigh the overhead,
yielding net acceleration.

\section{Related Work and Discussion}
\label{sec:related_discussion}
\paragraph{Related work and PSF positioning.}
PSF builds on World-Action Models with diverse visual-conditioning
layouts~\citep{lingbotVA,dreamzero,fastwam}.
Extensive research has explored sparse attention and progressive
token pruning to improve Transformer inference
efficiency~\citep{ditfastattn,sparsevdit,dynamicvit,specprunevla}.
Meanwhile, VLA grounding methods have introduced additional spatial
guidance or training objectives to improve visual conditioning
for action prediction~\citep{song2026reconvla,yu2026maskwam}.
PSF complements these directions by reconfiguring the
action-to-visual attention pathway: it learns query-specific
visual access through the original denoising objective and
progressively restricts this access across depth.
A detailed discussion is provided in
Appendix~\ref{app:related_work}.

\paragraph{Discussion and limitations.}
The consistent aggregate action-prediction gains across WAM layouts
and evaluation domains quantitatively demonstrate the effectiveness
of PSF.
Moreover, qualitative visualizations and matched
selected-versus-unselected feature perturbations
(Appendix~\ref{app:visual_intervention})
provide complementary evidence of improved visual conditioning.
However, these results do not theoretically establish object-level
semantic grounding.
As shown in Table~\ref{tab:inference_efficiency}, sparse attention
reduces latency at larger input resolutions and with multiple views,
while routing and selection introduce latency overhead for small,
single-view inputs.
These findings motivate further theoretical investigation of
selective, semantically relevant visual focusing as noisy actions
become clearer, as well as the development of optimized operators for PSF to
further reduce inference latency.
\section{Conclusions}
\label{sec:conclusion}
We introduced Progressive Sparse Forcing (PSF), a general action-to-world conditioning mechanism that can be integrated into action DiTs across different WAM layouts. PSF rethinks dense action-to-world attention over the full visual context by progressively constraining deep action tokens to compact, action-selected visual subsets, with routing learned only through the original denoising objective. Across robotic manipulation and autonomous driving, PSF improves closed-loop performance on LIBERO, zero-shot spatial robustness on LIBERO-Plus, and long-horizon trajectory planning on the PhysicalAI-Autonomous-Vehicles dataset. Beyond improving accuracy, PSF makes the action denoising process itself more effective, achieving strong prediction quality with substantially fewer action-denoising steps. Its sparse action-to-world pathway further reduces attention cost as visual context grows, making PSF well suited for high-resolution and multi-camera deployment settings. Overall, our results suggest that active, action-conditioned visual focusing is a promising design principle for building more accurate, efficient, and deployable World-Action Models.

\clearpage
\bibliographystyle{assets/plainnat}\bibliography{references}

@article{cosmos3,
  title={{Cosmos 3: Omnimodal World Models for Physical AI}},
  author={Agarwal, Niket and Ali, Arslan and Allen, Jon and Antolini, Martin and Aubame, Adeline and Azzolini, Alisson and Bai, Junjie and Bala, Maciej and Balaji, Yogesh and Bapst, Josh and others},
  journal={arXiv preprint arXiv:2606.02800},
  year={2026}
}

@article{dreamzero,
  title={{World Action Models are Zero-shot Policies}},
  author={Ye, Seonghyeon and Ge, Yunhao and Zheng, Kaiyuan and Gao, Shenyuan and Yu, Sihyun and Kurian, George and Indupuru, Suneel and Tan, You Liang and Zhu, Chuning and Xiang, Jiannan and others},
  journal={arXiv preprint arXiv:2602.15922},
  year={2026}
}

@article{lingbotVA,
  title={{Causal World Modeling for Robot Control}},
  author={Li, Lin and Zhang, Qihang and Luo, Yiming and Yang, Shuai and Wang, Ruilin and Han, Fei and Yu, Mingrui and Gao, Zelin and Xue, Nan and Zhu, Xing and others},
  journal={arXiv preprint arXiv:2601.21998},
  year={2026}
}

@inproceedings{dynamicvit,
  title={DynamicViT: Efficient Vision Transformers with Dynamic Token Sparsification},
  author={Rao, Yongming and Zhao, Wenliang and Liu, Benlin and Lu, Jiwen and Zhou, Jie and Hsieh, Cho-Jui},
  booktitle = {Advances in Neural Information Processing Systems (NeurIPS)},
  year = {2021}
}

@misc{specprunevla,
      title={SpecPrune-VLA: Accelerating Vision-Language-Action Models via Action-Aware Self-Speculative Pruning}, 
      author={Hanzhen Wang and Jiaming Xu and Yushun Xiang and Jiayi Pan and Yongkang Zhou and Yong-Lu Li and Guohao Dai},
      year={2026},
      eprint={2509.05614},
      archivePrefix={arXiv},
}

@article{fastwam,
  title={{Fast-WAM: Do World Action Models Need Test-time Future Imagination?}},
  author={Yuan, Tianyuan and Dong, Zibin and Liu, Yicheng and Zhao, Hang},
  journal={arXiv preprint arXiv:2603.16666},
  year={2026}
}

@article{drivewam,
  title={{DriveWAM: Video Generative Priors Enable Scalable World-Action Modeling for Autonomous Driving}},
  author={Shi, Chen and Xu, Jinrui and Shi, Shaoshuai and Sheng, Kehua and Zhang, Bo and Jiang, Li},
  journal={arXiv preprint arXiv:2605.28544},
  year={2026}
}

@INPROCEEDINGS{DiT,
  author={Peebles, William and Xie, Saining},
  booktitle={2023 IEEE/CVF International Conference on Computer Vision (ICCV)}, 
  title={{Scalable Diffusion Models with Transformers}}, 
  year={2023},
  volume={},
  number={},
  pages={4172-4182},
  }

@article{driveva,
  title={{DriveVA: Video Action Models are Zero-Shot Drivers}},
  author={Liu, Mengmeng and Zhang, Diankun and Liu, Jiuming and Cui, Jianfeng and Xie, Hongwei and Chen, Guang and Ye, Hangjun and Yang, Michael Ying and Nex, Francesco and Cheng, Hao},
  journal={arXiv preprint arXiv:2604.04198},
  year={2026}
}

@article{wamsurvey2,
  title={{World Action Models: A Survey}},
  author={Shen, Qiuhong and Zhang, Shihua and Liao, Yue and Li, Qi and Tan, Zhenxiong and Wang, Shizun and Yan, Shuicheng and Wang, Xinchao},
  journal={arXiv preprint arXiv:2606.20781},
  year={2026}
}

@article{wamsurvey1,
  title={{World Action Models: The Next Frontier in Embodied AI}},
  author={Wang, Siyin and Shi, Junhao and Fu, Zhaoyang and He, Xinzhe and Liu, Feihong and Yang, Chenchen and Zhou, Yikang and Fei, Zhaoye and Gong, Jingjing and Fu, Jinlan and others},
  journal={arXiv preprint arXiv:2605.12090},
  year={2026}
}

@article{mimic-idm,
  title={{mimic-video: Video-Action Models for Generalizable Robot Control Beyond VLAs}},
  author={Pai, Jonas and Achenbach, Liam and Montesinos, Victoriano and Forrai, Benedek and Mees, Oier and Nava, Elvis},
  journal={arXiv preprint arXiv:2512.15692},
  year={2025}
}

@inproceedings{sparsevdit,
  title={{Sparse-vDiT: Unleashing the Power of Sparse Attention to Accelerate Video Diffusion Transformers}},
  author={Chen, Pengtao and Zeng, Xianfang and Zhao, Maosen and Shen, Mingzhu and Cheng, Wei and Yu, Gang and Chen, Tao},
  booktitle={Proceedings of the AAAI Conference on Artificial Intelligence},
  volume={40},
  pages={2957--2965},
  year={2026}
}

@article{ditfastattn,
  title = {{DiTFastAttn: Attention Compression for Diffusion Transformer Models}},
  author={Yuan, Zhihang and Zhang, Hanling and Lu, Pu and Ning, Xuefei and Zhang, Linfeng and Zhao, Tianchen and Yan, Shengen and Dai, Guohao and Wang, Yu},
  journal={Advances in Neural Information Processing Systems},
  volume={37},
  pages={1196--1219},
  year={2024}
}

@article{lipman2022flow,
  title={{Flow Matching for Generative Modeling}},
  author={Lipman, Yaron and Chen, Ricky TQ and Ben-Hamu, Heli and Nickel, Maximilian and Le, Matt},
  journal={arXiv preprint arXiv:2210.02747},
  year={2022}
}

@article{liu2022flow,
  title={{Flow Straight and Fast: Learning to Generate and Transfer Data with Rectified Flow}},
  author={Liu, Xingchao and Gong, Chengyue and Liu, Qiang},
  journal={arXiv preprint arXiv:2209.03003},
  year={2022}
}

@article{ye2026gigaworld,
  title={{GigaWorld-Policy: An Efficient Action-Centered World--Action Model}},
  author={Ye, Angen and Wang, Boyuan and Ni, Chaojun and Huang, Guan and Zhao, Guosheng and Li, Hao and Li, Hengtao and Li, Jie and Lv, Jindi and Liu, Jingyu and others},
  journal={arXiv preprint arXiv:2603.17240},
  year={2026}
}

@inproceedings{radford2021learning,
  title={{Learning Transferable Visual Models From Natural Language Supervision}},
  author={Radford, Alec and Kim, Jong Wook and Hallacy, Chris and Ramesh, Aditya and Goh, Gabriel and Agarwal, Sandhini and Sastry, Girish and Askell, Amanda and Mishkin, Pamela and Clark, Jack and others},
  booktitle={International conference on machine learning},
  pages={8748--8763},
  year={2021},
  organization={PmLR}
}

@article{wan22,
  title={{Wan: Open and Advanced Large-Scale Video Generative Models}},
  author={Wan, Team and Wang, Ang and Ai, Baole and Wen, Bin and Mao, Chaojie and Xie, Chen-Wei and Chen, Di and Yu, Feiwu and Zhao, Haiming and Yang, Jianxiao and others},
  journal={arXiv preprint arXiv:2503.20314},
  year={2025}
}

@article{T5,
  title={Exploring the Limits of Transfer Learning with a Unified Text-to-Text Transformer},
  author={Raffel, Colin and Shazeer, Noam and Roberts, Adam and Lee, Katherine and Narang, Sharan and Matena, Michael and Zhou, Yanqi and Li, Wei and Liu, Peter J},
  journal={Journal of machine learning research},
  volume={21},
  number={140},
  pages={1--67},
  year={2020}
}

@article{libero_plus,
  title={LIBERO-Plus: In-depth Robustness Analysis of Vision-Language-Action Models},
  author={Fei, Senyu and Wang, Siyin and Shi, Junhao and Dai, Zihao and Cai, Jikun and Qian, Pengfang and Ji, Li and He, Xinzhe and Zhang, Shiduo and Fei, Zhaoye and others},
  journal={arXiv preprint arXiv:2510.13626},
  year={2025}
}

@article{liu2023libero,
  title={LIBERO: Benchmarking Knowledge Transfer for Lifelong Robot Learning},
  author={Liu, Bo and Zhu, Yifeng and Gao, Chongkai and Feng, Yihao and Liu, Qiang and Zhu, Yuke and Stone, Peter},
  journal={Advances in Neural Information Processing Systems},
  volume={36},
  pages={44776--44791},
  year={2023}
}

@article{wang2025alpamayo,
  title={{Alpamayo-R1: Bridging Reasoning and Action Prediction for Generalizable Autonomous Driving in the Long Tail}},
  author={Wang, Yan and Luo, Wenjie and Bai, Junjie and Cao, Yulong and Che, Tong and Chen, Ke and Chen, Yuxiao and Diamond, Jenna and Ding, Yifan and Ding, Wenhao and others},
  journal={arXiv preprint arXiv:2511.00088},
  year={2025}
}

@article{black2024pi_0,
  title={{{$\pi_0$}: A Vision-Language-Action Flow Model for General Robot Control}},
  author={Black, Kevin and Brown, Noah and Driess, Danny and Esmail, Adnan and Equi, Michael and Finn, Chelsea and Fusai, Niccolo and Groom, Lachy and Hausman, Karol and Ichter, Brian and others},
  journal={arXiv preprint arXiv:2410.24164},
  year={2024}
}

@article{yang2026abot,
  title={{ABot-M0: VLA Foundation Model for Robotic Manipulation with Action Manifold Learning}},
  author={Yang, Yandan and Zeng, Shuang and Lin, Tong and Chang, Xinyuan and Qi, Dekang and Xiao, Junjin and Liu, Haoyun and Chen, Ronghan and Chen, Yuzhi and Huo, Dongjie and others},
  journal={arXiv preprint arXiv:2602.11236},
  year={2026}
}

@article{pifast,
  title={{FAST: Efficient Action Tokenization for Vision-Language-Action Models}},
  author={Pertsch, Karl and Stachowicz, Kyle and Ichter, Brian and Driess, Danny and Nair, Suraj and Vuong, Quan and Mees, Oier and Finn, Chelsea and Levine, Sergey},
  journal={arXiv preprint arXiv:2501.09747},
  year={2025}
}

@article{yu2026maskwam,
  title={{MaskWAM: Unifying Mask Prompting and Prediction for World-Action Models}},
  author={Yu, Hanyang and Lin, Haitao and Zhang, Jingbo and Zhang, Wenyao and Gu, Chenghao and Li, Heng and Tan, Ping},
  journal={arXiv preprint arXiv:2606.13515},
  year={2026}
}

@inproceedings{song2026reconvla,
  title={{ReconVLA: Reconstructive Vision-Language-Action Model as Effective Robot Perceiver}},
  author={Song, Wenxuan and Zhou, Ziyang and Zhao, Han and Chen, Jiayi and Ding, Pengxiang and Yan, Haodong and Huang, Yuxin and Tang, Feilong and Wang, Donglin and Li, Haoang},
  booktitle={Proceedings of the AAAI Conference on Artificial Intelligence},
  volume={40},
  pages={18549--18557},
  year={2026}
}

@inproceedings{carion2026sam,
  title={{SAM 3: Segment Anything with Concepts}},
  author={Carion, Nicolas and Gustafson, Laura and Hu, Yuan-Ting and Debnath, Shoubhik and Hu, Ronghang and Suris Coll-Vinent, Didac and Ryali, Chaitanya and Alwala, Kalyan Vasudev and Khedr, Haitham and Huang, Andrew and others},
  booktitle={International conference on learning representations},
  volume={2026},
  pages={138846--138923},
  year={2026}
}

@article{tab1,
  title={{Bridging Scene Generation and Planning: Driving with World Model via Unifying Vision and Motion Representation}},
  author={Gui, Xingtai and Zhang, Meijie and Yan, Tianyi and Han, Wencheng and Gong, Jiahao and Tan, Feiyang and Xu, Cheng-zhong and Shen, Jianbing},
  journal={arXiv preprint arXiv:2603.14948},
  year={2026}
}

@article{ho2020denoising,
  title={{Denoising Diffusion Probabilistic Models}},
  author={Ho, Jonathan and Jain, Ajay and Abbeel, Pieter},
  journal={Advances in neural information processing systems},
  volume={33},
  pages={6840--6851},
  year={2020}
}

@article{vaswani2017attention,
  title={{Attention Is All You Need}},
  author={Vaswani, Ashish and Shazeer, Noam and Parmar, Niki and Uszkoreit, Jakob and Jones, Llion and Gomez, Aidan N and Kaiser, {\L}ukasz and Polosukhin, Illia},
  journal={Advances in neural information processing systems},
  volume={30},
  year={2017}
}

@inproceedings{perez2018film,
  title={{FiLM: Visual Reasoning with a General Conditioning Layer}},
  author={Perez, Ethan and Strub, Florian and De Vries, Harm and Dumoulin, Vincent and Courville, Aaron},
  booktitle={Proceedings of the AAAI conference on artificial intelligence},
  volume={32},
  year={2018}
}

@inproceedings{rombach2022high,
  title={{High-Resolution Image Synthesis with Latent Diffusion Models}},
  author={Rombach, Robin and Blattmann, Andreas and Lorenz, Dominik and Esser, Patrick and Ommer, Bj{\"o}rn},
  booktitle={2022 IEEE/CVF conference on computer vision and pattern recognition (CVPR)},
  pages={10674--10685},
  year={2022},
  organization={ieee}
}

@article{liu2025deepseek,
  title={{DeepSeek-V3.2: Pushing the Frontier of Open Large Language Models}},
  author={Liu, Aixin and Mei, Aoxue and Lin, Bangcai and Xue, Bing and Wang, Bingxuan and Xu, Bingzheng and Wu, Bochao and Zhang, Bowei and Lin, Chaofan and Dong, Chen and others},
  journal={arXiv preprint arXiv:2512.02556},
  year={2025}
}

@article{bartoccioni2025vavim,
  title={{VaViM and VaVAM: Autonomous Driving through Video Generative Modeling}},
  author={Bartoccioni, Florent and Ramzi, Elias and Besnier, Victor and Venkataramanan, Shashanka and Vu, Tuan-Hung and Xu, Yihong and Chambon, Loick and Gidaris, Spyros and Odabas, Serkan and Hurych, David and others},
  journal={arXiv preprint arXiv:2502.15672},
  year={2025}
}

@InProceedings{Motus,
    author    = {Bi, Hongzhe and Tan, Hengkai and Xie, Shenghao and Wang, Zeyuan and Huang, Shuhe and Liu, Haitian and Zhao, Ruowen and Feng, Yao and Xiang, Chendong and Rong, Yinze and Zhao, Hongyan and Liu, Hanyu and Su, Zhizhong and Ma, Lei and Su, Hang and Zhu, Jun},
    title     = {{Motus: A Unified Latent Action World Model}},
    booktitle = {Proceedings of the IEEE/CVF Conference on Computer Vision and Pattern Recognition (CVPR)},
    month     = {June},
    year      = {2026},
    pages     = {35101-35113}
}

@article{intelligence2025pi05,
  title = {{{$\pi_{0.5}$}: A Vision-Language-Action Model with Open-World Generalization}},
  author={Intelligence, Physical and Black, Kevin and Brown, Noah and Darpinian, James and Dhabalia, Karan and Driess, Danny and Esmail, Adnan and Equi, Michael and Finn, Chelsea and Fusai, Niccolo and others},
  journal={arXiv preprint arXiv:2504.16054},
  year={2025}
}

@InProceedings{adr1,
    author    = {Yan, Tianyi and Tang, Tao and Gui, Xingtai and Li, Yongkang and Zheng, Jiasen and Huang, Weiyao and Kong, Lingdong and Han, Wencheng and Zhou, Xia and Zhang, Xueyang and Zhan, Yifei and Zhan, Kun and Xu, Cheng-zhong and Shen, Jianbing},
    title     = {{AD-R1: Closed-Loop Reinforcement Learning for End-to-End Autonomous Driving with Impartial World Models}},
    booktitle = {Proceedings of the IEEE/CVF Conference on Computer Vision and Pattern Recognition (CVPR) Findings},
    month     = {June},
    year      = {2026},
    pages     = {1085-1095}
}
\clearpage\appendix\renewcommand{\thesection}{\Alph{section}}
\section*{Appendix}

\section*{Table of Contents}
\startcontents[sections]
\printcontents[sections]{l}{1}{\setcounter{tocdepth}{2}}
\clearpage

\section{Preliminaries}
\label{app:preliminary}
\subsection{Diffusion Transformers}
Diffusion Transformers (DiTs)~\citep{DiT} form the backbone of modern generative models, replacing U-Net architectures~\citep{ho2020denoising} with scalable Transformer blocks~\citep{vaswani2017attention}. At layer $l \in \{1, \dots, L\}$, input noised 
latent $X^{(l)}$ are modulated by the diffusion timestep and condition embeddings via Adaptive Layer Normalization (AdaLN)~\citep{perez2018film}, yielding $\tilde{X}^{(l)}$. Self-attention then projects $\tilde{X}^{(l)}$ into query, key, and value matrices $Q^{(l)} = \tilde{X}^{(l)} W_Q$, $K^{(l)} = \tilde{X}^{(l)} W_K$, and $V^{(l)} = \tilde{X}^{(l)} W_V$, computing $\mathrm{Attn}^{(l)} = \mathrm{Softmax}(Q^{(l)} (K^{(l)})^\top / \sqrt{d_k}) V^{(l)}$, where $W_Q, W_K, W_V$ are learnable weights and $d_k$ is the scaling factor.

Beyond intra-sequence self-attention, generating targeted outputs requires injecting external conditions. These conditions are typically integrated via AdaLN, dedicated cross-attention layers, or by concatenating context tokens for in-context conditioning~\citep{rombach2022high,DiT}. In recent WAMs, the primary condition comprises visual observations, such as initial frames or predicted future states. Regardless of the specific implementation, the injection of this visual context fundamentally relies on an \textit{action-to-world} attention pathway where action queries attend to visual keys and values. Crucially, standard WAMs maintain this dense cross-modal coupling uniformly across all layers~\citep{lingbotVA,dreamzero}. 
While effective for initial global grounding, naively stacking dense attention may provide limited pressure to progressively distill the fine-grained, object-level visual details required for precise physical actions, as suggested by Fig.~\ref{fig:intro}. This motivates an explicit reconfiguration of the action-to-world attention pathway.

\subsection{Flow Matching for Action Generation}
To generate action trajectories, modern policies often employ Flow Matching~\citep{lipman2022flow,liu2022flow}, learning a vector field to map a simple prior $x_0 \sim \mathcal{N}(0, I)$ to the data distribution $x_1 \sim p_{\text{data}}$. Specifically, it constructs a linear path $x_t = (1 - t)x_0 + t x_1$ for $t \in [0, 1]$ and trains a network (e.g., DiT) to regress the target velocity $u_t = dx_t/dt = x_1 - x_0$ conditioned on context $c$ (e.g., visual observations, task prompt). The model is optimized by minimizing:
\begin{equation}
\label{eq:flowmatching}
    \mathcal{L}_{\text{FM}} = \mathbb{E}_{t, x_0, x_1, c} \left[ \left\| v_\theta(x_t, t, c) - (x_1 - x_0) \right\|_2^2 \right].
\end{equation}
During inference, a clean action trajectory $x_1$ is generated by sampling $x_0$ and solving the ordinary differential equation (ODE) $ dx_t/dt = v_\theta(x_t, t, c)$. Within a single forward pass at a fixed flow time $t$, action representations are updated across DiT depth before the final velocity readout. The following analysis formalizes why later action states provide a principled basis for depth-adaptive visual routing, without treating network depth as flow time.

\subsection{Flow-Matching View of Depth-Adaptive Routing}
\label{app:fm_depth_analysis}

We provide a conditional analysis that motivates applying stronger visual routing at deeper action layers. The analysis uses the flow-matching path defined in Appendix~\ref{app:preliminary} and the objective in Eq.~\ref{eq:flowmatching}.

\paragraph{Endpoint interpretation of velocity prediction.}
For the linear path $x_t=(1-t)x_0+t x_1$, the target velocity is $u=x_1-x_0$. At a fixed flow time $t$ and context $c$, the squared-error optimal velocity field is
\begin{equation}
    v^\star(x_t,t,c)=\mathbb{E}[u\mid x_t,t,c].
\end{equation}
Since $x_1=x_t+(1-t)u$, any velocity estimate $\hat u$ induces a clean-action endpoint estimate
\begin{equation}
    \hat x_1=x_t+(1-t)\hat u .
\end{equation}
Thus, for any intermediate action state $h_l$, if we diagnostically apply the final velocity readout $P$ and define
\begin{equation}
    \hat u_l=P(h_l),
    \qquad
    \hat x_{1,l}=x_t+(1-t)\hat u_l ,
\end{equation}
then the endpoint error and velocity error satisfy the exact identity
\begin{equation}
\label{eq:fm_endpoint_identity}
    \|\hat x_{1,l}-x_1\|
    =
    (1-t)\|\hat u_l-u\|.
\end{equation}
This identity is used only for analysis. PSF does not apply intermediate readouts during training or inference.

\paragraph{Proposition 1: Conditional depth bound.}
Let $h_l$ denote the action state at layer $l$, and write the residual updates as
\begin{equation}
    h_{k+1}=h_k+\Delta_k,
    \qquad k=l,\dots,L-1.
\end{equation}
Assume the final velocity readout $P$ is $L_P$-Lipschitz on the action representations visited by the forward pass. At a fixed flow time $t$, define
\begin{equation}
    \epsilon_t=
    \Bigl(\mathbb{E}[\|P(h_L)-u\|^2\mid t]\Bigr)^{1/2},
    \qquad
    d_{k,t}=
    \Bigl(\mathbb{E}[\|\Delta_k\|^2\mid t]\Bigr)^{1/2}.
\end{equation}
Then the intermediate endpoint estimate satisfies
\begin{equation}
\label{eq:fm_depth_bound}
    \Bigl(\mathbb{E}[\|\hat x_{1,l}-x_1\|^2\mid t]\Bigr)^{1/2}
    \le
    (1-t)
    \left(
    \epsilon_t
    +
    L_P\sum_{k=l}^{L-1}d_{k,t}
    \right).
\end{equation}

\emph{Proof.}
The residual decomposition gives
\begin{equation}
    h_L-h_l=\sum_{k=l}^{L-1}\Delta_k .
\end{equation}
By the triangle inequality and the Lipschitz property of $P$,
\begin{equation}
    \|P(h_l)-u\|
    \le
    \|P(h_L)-u\|
    +
    L_P\sum_{k=l}^{L-1}\|\Delta_k\|.
\end{equation}
Applying the conditional $L_2$ triangle inequality and then using Eq.~\ref{eq:fm_endpoint_identity} yields Eq.~\ref{eq:fm_depth_bound}.
\hfill$\square$

This bound provides a residual-path justification for depth-adaptive routing: deeper action states are closer to the supervised velocity readout in terms of remaining DiT updates, so the bound contains fewer residual terms. The result does not require interpreting depth as flow time and does not claim monotonic improvement of every realized intermediate representation.

\paragraph{Gradient path for selected routing scores.}
At an activated sparse layer, DAAR first selects a Top-$K$ set $\mathcal K_i$ for action token $a_i$. We analyze one use of a selected routing score in a sparse-forcing attention operation, conditioned on the fixed Top-$K$ set $\mathcal K_i$. Let
\begin{equation}
    p_j
    =
    \frac{\exp(a_j+\lambda s_j)}
    {\sum_{q\in\mathcal K_i}\exp(a_q+\lambda s_q)},
    \qquad
    o=\sum_{j\in\mathcal K_i}p_j w_j ,
\end{equation}
where $a_j$ is the backbone attention logit, $s_j$ is the DAAR routing score, and $w_j$ is the visual value vector. Differentiating this attention use gives the local gradient contribution
\begin{equation}
\label{eq:fm_router_gradient}
    \frac{\partial\mathcal L_{\mathrm{FM}}}{\partial s_j}
    =
    \lambda p_j
    \left\langle
    \nabla_o\mathcal L_{\mathrm{FM}},\,
    w_j-o
    \right\rangle,
    \qquad j\in\mathcal K_i .
\end{equation}
Thus, selected DAAR scores receive gradients from the original denoising objective through their effect on sparse-forcing attention. When PSS reuses the same routing scores across multiple layers, the total gradient is the sum of such local contributions over all uses. The Top-$K$ indices are held fixed in this derivative, so Eq.~\ref{eq:fm_router_gradient} should not be interpreted as a differentiable relaxation of Top-$K$ selection.

\paragraph{Sparse-context preservation.}
We also state a conditional perturbation bound for sparse visual selection. Consider a full-score reference that uses the same DiT backbone logits and DAAR score bias as PSF, but exposes all valid visual tokens. This is a mathematical comparator, not the original dense WAM baseline.

For action token $a_i$, let $\mathcal V_i$ be the valid visual set and $\mathcal K_i\subseteq\mathcal V_i$ be the selected set. Define the full-score attention probability
\begin{equation}
    \pi_{ij}
    =
    \frac{\exp(a_{ij}+\lambda s_{ij})}
    {\sum_{q\in\mathcal V_i}\exp(a_{iq}+\lambda s_{iq})},
    \qquad
    \mu_i
    =
    \sum_{j\in\mathcal V_i\setminus\mathcal K_i}\pi_{ij},
\end{equation}
where $\mu_i$ is the omitted attention mass. Let $o_i^{\mathrm{full}}$ and $o_i^{\mathrm{PSF}}$ denote the full-score and sparse attention outputs, respectively.

\paragraph{Proposition 2: Sparse-context preservation.}
Assume $\|w_j\|\le B$ for every valid visual value vector. Let $O$ concatenate the attention outputs over action queries, and suppose the remaining mapping $G$ from $O$ to the predicted velocity is $L_G$-Lipschitz when other layer inputs are fixed. Then
\begin{equation}
\label{eq:sparse_output_bound}
    \|O^{\mathrm{PSF}}-O^{\mathrm{full}}\|_F
    \le
    2B\|\boldsymbol{\mu}\|_2,
    \qquad
    \|\hat u^{\mathrm{PSF}}-\hat u^{\mathrm{full}}\|
    \le
    2L_GB\|\boldsymbol{\mu}\|_2 .
\end{equation}
Consequently,
\begin{equation}
\label{eq:sparse_endpoint_bound}
    \|\hat x_1^{\mathrm{PSF}}-\hat x_1^{\mathrm{full}}\|
    \le
    (1-t)\,2L_GB\|\boldsymbol{\mu}\|_2 .
\end{equation}

\emph{Proof.}
The sparse attention output is the full-score distribution renormalized on $\mathcal K_i$. Let $o_i^{\mathrm{drop}}$ be the normalized value average over omitted tokens when $\mu_i>0$. Then
\begin{equation}
    o_i^{\mathrm{full}}
    =
    (1-\mu_i)o_i^{\mathrm{PSF}}
    +
    \mu_i o_i^{\mathrm{drop}} .
\end{equation}
Therefore,
\begin{equation}
    \|o_i^{\mathrm{PSF}}-o_i^{\mathrm{full}}\|
    \le
    \mu_i
    \left(
    \|o_i^{\mathrm{PSF}}\|+\|o_i^{\mathrm{drop}}\|
    \right)
    \le
    2B\mu_i .
\end{equation}
Summing over action queries gives the Frobenius bound. Applying the Lipschitz property of $G$ gives the velocity perturbation bound, and Eq.~\ref{eq:fm_endpoint_identity} gives the endpoint bound.
\hfill$\square$
Proposition 2 provides a sufficient, not necessary, condition relative to the full-score reference. It is a local approximation bound for a sparse attention operation, rather than a grounding guarantee for the trained PSF policy. Separately, the quantitative and qualitative results in Sec.~\ref{sec:exps} evaluate whether the learned sparse routing exhibits action-aligned visual focusing in practice.

\subsection{World-Action Models}
\label{sec:wam}
World-action models (WAMs) enable generalizable control by co-training action generation with video prediction, grounding decision-making in physical scene dynamics. To formalize these architectures, we first introduce the unified observation encoding process, followed by the dual-stream generation mechanism, which naturally diverges into two primary conditioning layouts based on the action-to-world attention masking.

\textbf{Observation and Context Encoding.} 
To model the continuous physical world within a Transformer, raw sensory inputs must be mapped to a unified token sequence. During training, both the current visual observation and the subsequent future frames are processed through a causal Variational Autoencoder (VAE)~\citep{wan22} and patchified into a sequence of video tokens $V \in \mathbb{R}^{N_v \times D}$. We partition this sequence as $V = [V_o, V_f]$, where $V_o$ encapsulates the currently observed state (e.g., the initial frame) and $V_f$ represents the future visual rollout.
Simultaneously, the conditioning context $C \in \mathbb{R}^{N_c \times D}$ is constructed to guide the generation. It comprises the task instruction, encoded via a pre-trained language model (e.g., T5~\citep{T5}), and the agent's proprioceptive state (e.g., robotic joint angles or ego-vehicle states), embedded via a Multi-Layer Perceptron (MLP). Both modalities are projected into the shared $D$-dimensional hidden space.

\textbf{Dual-Stream Action and World Generation.}
The core generative process is driven by a dual-stream DiT comprising $L$ layers, which jointly process the video tokens $V$ and action tokens as defined in Sec.~\ref{sec:setup}. At each layer, the architecture typically executes a two-step update: first, the visual and action streams actively exchange information to ground action in the physical environment; subsequently, the representations flow into their respective dedicated DiTs to independently perform cross-attention over the context $C$ (e.g., task prompt, robot proprios). These operations repeat across all $L$ layers, after which the final representations are projected to predict their respective target velocities, guided by the flow matching objective (Eq.~\ref{eq:flowmatching}).

To provide a unified formulation for diverse world-action frameworks, we focus on the cross-modal exchange stage, specifically the \textit{action-to-world} attention pathway. Here, action queries extract physical evidence from visual tokens. The cross-modal visibility in this pathway is strictly governed by an effective attention mask, denoted as $M_{A \rightarrow V} \in \{0, 1\}^{N_a \times N_v}$. Based on how this mask constructs the visual context, mainstream models diverge into two primary paradigms:

\textbf{(I) First-Frame Conditioning:} In this paradigm, action generation relies exclusively on the initial environmental state~\citep{fastwam,ye2026gigaworld}. The future visual context is absent ($V_f = \emptyset$), and $M_{A \rightarrow V}$ restricts action tokens to attend solely to $V_o$. This layout requires the policy to infer future dynamics and formulate actions relying entirely on the initial visual observation. \\
\textbf{(II) Future-State Conditioning:} This paradigm leverages $V_f$ to provide an explicit, rich temporal context, typically instantiated in two ways. In the Inverse Dynamics Model Denoising framework (IDM-WAM)~\citep{mimic-idm,lingbotVA}, $V_f$ comprises \textit{ground-truth future} frames during training, and $M_{A \rightarrow V}$ permits full access to $V_o \cup V_f$ to learn precise state transitions. In \textit{Joint Denoising} models (JD-WAM)~\citep{dreamzero}, $V_f$ consists of noisy future tokens generated concurrently with the actions, and $M_{A \rightarrow V}$ enables the co-evolution of noisy visual and action representations.

Despite these distinct layouts, the visual context exposed to action tokens is ultimately fixed by the dense attention mask $M_{A \rightarrow V}$,  forcing action queries to uniformly attend to observed first-frame or predicted future visual sequences across every layer. 
This rigid, layer-invariant coupling can lead to the attention homogenization and structural redundancies discussed in Fig.~\ref{fig:intro}, motivating our proposed progressive sparse reconfiguration.

\section{Additional Related Work}
\label{app:related_work}

\paragraph{World-Action Models.}
Recent WAMs extend diffusion or flow-matching Transformers from visual generation to embodied action prediction, often by modeling future visual states and action trajectories jointly~\citep{lingbotVA,dreamzero,fastwam,ye2026gigaworld,Motus,adr1,mimic-idm}. These models differ in their conditioning layouts, including first-frame conditioning, inverse-dynamics-style future-state conditioning, and joint video-action denoising; Appendix~\ref{sec:wam} provides a unified formulation. PSF is complementary to these architectures: it preserves the backbone, visual tokenizer, and training objectives, while reconfiguring the shared action-to-world attention pathway in deep action DiT layers.

\paragraph{Attention redundancy in video-generation DiTs.}
A growing line of work studies efficiency and redundancy in DiTs for image and video generation. Prior analyses show that dense attention in video DiTs can become structurally redundant, with attention maps dominated by repeated local patterns or slowly changing correlations across layers and timesteps~\citep{ditfastattn,sparsevdit}. Existing methods often exploit this redundancy through sparse attention, token pruning, or approximate attention computation to reduce generation cost. While these methods improve efficiency for visual generation, they primarily target visual-token interactions and do not address which visual tokens should condition action prediction in WAMs. In contrast, PSF targets the action-to-world pathway and uses evolving action states to select visual context for denoising actions.

\paragraph{Progressive and action-aware token pruning.}
DynamicViT~\citep{dynamicvit} learns visual-token keep/drop
decisions and progressively prunes tokens to improve the
accuracy--efficiency trade-off in vision Transformers.
SpecPrune-VLA~\citep{specprunevla} performs training-free
inference-time pruning using historical and local information,
with an action-aware controller that adjusts pruning
aggressiveness according to action speed.
PSF shares the use of progressive sparsity and action awareness,
but treats sparsity as a mechanism for learning
\emph{action-conditioned visual selection}, rather than primarily
as a means of removing redundant tokens.
At each routing stage, the current denoising state of each action
query determines its own visual subset, while the progressively
shrinking budget requires deeper action representations to operate
with increasingly selective visual access.
By injecting the selected routing scores into the attention logits,
PSF lets the original denoising objective jointly shape token
selection and attention weighting, without auxiliary token-importance
labels or distillation losses.
Together, these designs turn sparse visual access into an
end-to-end learned conditioning process for action prediction.

\paragraph{Visual grounding in Vision-Language-Action models.}
Vision-Language-Action (VLA) models have also raised concerns about weak or dispersed visual grounding in action prediction. Recent studies find that action representations may attend broadly or inconsistently to task-relevant regions, motivating additional grounding mechanisms~\citep{song2026reconvla}. Some remedies introduce external spatial guidance, such as segmentation or object masks from foundation models~\citep{carion2026sam,yu2026maskwam}, while others add auxiliary reconstruction or grounding losses~\citep{song2026reconvla}. These approaches can improve grounding but require additional supervision, preprocessing, or training objectives. PSF instead asks whether action-aligned visual focusing can be induced directly from the original denoising objective and aligned with the denoising process. 
By enforcing depth-decaying sparsity and injecting routing scores into the action-to-world attention logits, PSF learns sparse visual routing end-to-end without external grounding labels or auxiliary reconstruction losses.

\section{Additional PSF Details}
\label{app:method_details}

\subsection{Forward Algorithm}
\label{app:psf_algorithm}

Algorithm~\ref{alg:psf_forward} summarizes the forward pass of Progressive Sparse Forcing (PSF). The algorithm starts from the base dense mask $M_{\mathrm{dense}}$ defined by the underlying WAM layout. Before the first sparsification boundary, PSF is identical to the dense baseline. At each sparsification boundary, DAAR computes action-world relevance scores, selects compact visual subsets, and stores the selected indices and routing scores as the active sparse visibility pattern $\mathcal{M}_l$. This sparse configuration is then reused until the next boundary.

\begin{algorithm}[ht]
\caption{Forward Pass of Progressive Sparse Forcing}
\label{alg:psf_forward}
\begin{algorithmic}[1]
\REQUIRE Action tokens $A$, candidate visual tokens $V_c$, denoising/flow time $t$
\REQUIRE Dense base mask $M_{\mathrm{dense}}$, sparsification boundaries $\mathcal{B}=\{b_1,\dots,b_m\}$
\REQUIRE Retention ratios $\{r_1,\dots,r_m\}$ with $1>r_1>\cdots>r_m>0$
\STATE Initialize active sparse indices $\mathcal{K}_i \leftarrow \emptyset$ and routing scores $\hat S_i \leftarrow \emptyset$
\STATE Initialize sparse flag $\mathrm{Sparse} \leftarrow \mathrm{False}$
\FOR{DiT layer $l=1$ to $L$}
    \STATE Compute current-layer, timestep-modulated action and visual features $\tilde h^l_A,\tilde h^l_V$
    \IF{$l=b_k \in \mathcal{B}$}
        \STATE Compute DAAR relevance scores $S^l_{ij}$ over visual tokens valid under $M_{\mathrm{dense}}$
        \STATE For each action token $a_i$, define $\mathcal V_i=\{j\mid M_{\mathrm{dense},ij}\neq-\infty\}$ and select Top-$K$ visual indices:
       \[
    \mathcal{K}_i \leftarrow \operatorname{TopK}_{j\in\mathcal V_i}(S^l_{ij}, K_i),
    \qquad K_i=\lfloor r_k |\mathcal V_i| \rfloor .
        \]
        \STATE Gather selected routing scores $\hat S_i \leftarrow S^l_{i,\mathcal{K}_i}$
        \STATE Set $\mathrm{Sparse} \leftarrow \mathrm{True}$
    \ENDIF
    \IF{$\mathrm{Sparse}=\mathrm{False}$}
        \STATE Compute dense action-to-world attention using $M_{\mathrm{dense}}$
    \ELSE
        \STATE Gather current-layer visual keys and values using $\mathcal{K}_i$
        \STATE Compute sparse-forcing attention with injected scores $\hat S_i$
    \ENDIF
    \STATE Update action and visual tokens through the standard DiT block (e.g., aggregate task prompt)
\ENDFOR
\RETURN Denoised action prediction
\end{algorithmic}
\end{algorithm}

Between two adjacent sparsification boundaries, the selected index set $\mathcal{K}_i$ is kept fixed. In each subsequent sparse layer, the same indices gather the current-layer visual keys and values, while the routing scores computed at the boundary are reused as the additive sparse bias. This persistence avoids unstable layer-by-layer re-selection and gives the action stream sufficient depth to integrate the selected visual evidence.

\subsection{Training Objective and Stabilization}
\label{app:training_stabilization}

PSF uses the original WAM training objective defined in Eq.~\ref{eq:wam_loss} and introduces no auxiliary grounding or routing loss. This appendix details how the sparse routing path receives gradients and how we stabilize early training. A key design of PSF is that DAAR is not used merely as a hard token-pruning module. At an activated layer $l$, after DAAR selects the compact index set $\mathcal{K}_{l,i}$, the corresponding routing scores $\hat S_{l,i}$ are injected into the main action-to-world attention logits, as in Eq.~\ref{eq:sparse_attn}. Gradients from the original flow-matching objective, in particular $\mathcal{L}_{a}$, therefore propagate to DAAR through these selected scores. The Top-$K$ indices are treated as deterministic routing decisions, while the selected score values remain differentiable. This allows the sparse visibility pattern $\mathcal M_l$ to be learned end-to-end from the original action prediction objective, without object masks, language grounding labels, or auxiliary reconstruction losses.

To stabilize early training, we apply a sparsity warmup schedule. Let $r_k$ denote the target retention ratio at the sparsification boundary $b_k$. At training step $\tau$, the effective ratio is
\begin{equation}
\label{eq:warmup_appendix}
    r_k(\tau)
    =
    (1-\alpha_\tau)\cdot 1
    +
    \alpha_\tau \cdot r_k,
    \qquad
    \alpha_\tau \in [0,1],
\end{equation}
where $\alpha_\tau$ increases linearly from $0$ to $1$ during warmup. Thus, PSF starts from dense action-to-world conditioning and gradually enforces the target sparsity schedule, preventing premature removal of visual evidence before the router has learned meaningful action-world relevance.

\subsection{Layout-Specific Instantiations}
\label{app:layout_instantiations}

PSF applies to different WAM layouts by changing only the candidate visual set $V_c$ exposed to DAAR. The routing mechanism, sparsity schedule, and sparse-forcing attention layer remain unchanged.

\paragraph{First-frame conditioning.}
In first-frame-conditioned WAMs, action generation relies only on the observed visual state. The candidate visual set is
\[
    V_c = V_o .
\]
DAAR routes only over the observed visual tokens. This forces deep action layers to extract compact spatial and geometric anchors from the current visual features, without access to future video tokens.

\paragraph{Future-state conditioning: inverse dynamics.}
In inverse-dynamics-style WAMs, the action branch is conditioned on both observed and future visual states:
\[
    V_c = V_o \cup V_f .
\]
During training, $V_f$ corresponds to teacher-forced future visual tokens, which can be either clean or probabilistically noised~\citep{lingbotVA}. DAAR therefore routes over the full visual transition, allowing action tokens to focus on the parts of the trajectory most informative for action prediction. The original temporal validity constraints of the baseline are preserved through $M_{\mathrm{dense}}$.

\paragraph{Future-state conditioning: joint denoising.}
In joint video-action denoising WAMs, future visual tokens are noisy and co-evolve with action tokens during denoising. The candidate set remains
\[
    V_c = V_o \cup V_f ,
\]
but $V_f$ follows the video diffusion schedule. Since DAAR uses the current-layer, timestep-modulated hidden states, the sparse visibility pattern adapts to the evolving action and visual representations at each activated boundary.

Across all layouts, PSF preserves the original backbone architecture, candidate visual set, and training objective. It only replaces dense action-to-world attention in selected deep layers with the sparse-forcing attention defined in the main text.

\section{Experimental Configurations}
\label{app:exp_configs}

This section provides the implementation details omitted from the main text, including baseline adaptations, model architectures, denoising/noising schedules, training hyperparameters, and inference protocols.

\subsection{Model and Training Configurations}
\label{app:model_configs}

We provide the main implementation configurations used in our experiments. 
Across all comparisons, PSF keeps the backbone architecture, tokenizer, training objective, optimizer, and inference protocol of the corresponding dense WAM baseline unchanged. The only modification is the replacement of selected deep action-to-world attention layers with the PSF sparse-forcing pathway as described in Sec.~\ref{sec:method}.

\paragraph{Robotic manipulation.}
For LIBERO and LIBERO-Plus, we evaluate PSF on three WAM layouts: FastWAM, IDM-WAM, and JD-WAM. All three use the same Mixture-of-Transformers backbone with separate video and action DiT experts. The video/action streams have 30 layers, hidden dimensions 3072/1024, 24 attention heads, and FFN dimensions 14336/4096, respectively. Visual observations are encoded into 48-channel WanVideoVAE latents~\citep{wan22}, and language instructions are represented by T5 features~\citep{T5}. Each observation contains two $224{\times}224$ camera views, i.e., a third-person camera and a wrist camera. In all evaluations, the action horizon is $1.6$~s, and the replanning interval is $10$ action steps.

The three manipulation baselines differ only in their conditioning layout. FastWAM uses first-frame conditioning, where action tokens attend to the observed visual tokens $V_o$. IDM-WAM follows the inverse-dynamics setting, where action prediction is conditioned on teacher-forced future visual tokens $V_f$; following Lingbot-VA~\citep{lingbotVA}, noise is applied to the future visual condition during training. JD-WAM follows the joint video-action denoising setting of DreamZero, where video and action tokens are denoised jointly with asynchronous video/action noise sampling~\citep{dreamzero}. To accommodate this stochastic multi-modal denoising process, we also inject Gaussian noise into the PSF relevance scores during training, which encourages robust routing under varying video-action noise levels.

\paragraph{Autonomous driving.}
For PhysicalAI-Autonomous-Vehicles, the baseline DriveWAM is initialized from a pretrained Lingbot-VA backbone~\citep{lingbotVA}. It uses a 30-layer DiT with hidden dimension 3072, 24 attention heads, FFN dimension 14336, 48-channel visual latents, and T5 text features. The model jointly predicts future visual latents and ego trajectories under a flow-matching objective in an inverse dynamics fashion. The model predicts 120 future action steps, corresponding to 12 seconds at 10Hz, organized into three 40-step action chunks. During evaluation, after each 4s chunk, the visual K/V cache is refreshed using the ground-truth observation before rolling out the next chunk. Following the baseline~\citep{drivewam}, we therefore report ADE/FDE at 3s and 4s within each chunk, using the corresponding first 30 and 40 future steps.

\begin{table}[t]
\centering
\small
\setlength{\tabcolsep}{5pt}
\renewcommand{\arraystretch}{1.08}
\caption{Training and evaluation hyperparameters. For robotic manipulation, values are shared by FastWAM, IDM-WAM, and JD-WAM unless explicitly listed separately. PSF uses the same settings as its corresponding dense baseline.}
\label{tab:app_training_configs}
\begin{tabular}{lcc}
\toprule
\textbf{Configuration} & \textbf{Robotic manipulation} & \textbf{Autonomous driving} \\
\midrule
Benchmarks & LIBERO, LIBERO-Plus & PhysicalAI-AV \\
Training objective & Flow matching & Flow matching \\
Optimizer & AdamW & AdamW \\
AdamW betas & $(0.9, 0.95)$ & $(0.9, 0.95)$ \\
Learning rate & $1{\times}10^{-4}$ & $1{\times}10^{-5}$ \\
Weight decay & $1{\times}10^{-2}$ & $0.1$ \\
LR schedule & Cosine & Constant \\
Warmup steps & 2000 & 1000 \\
Batch size & 256 & 48 \\
Training budget & 10 epochs & 50,000 steps \\
Precision & bf16 & bf16 \\
Default inference steps & 10 action denoising steps & 10 action denoising steps \\
Evaluation protocol & 50 trials per task, success rate & ADE/FDE at 3s and 4s \\
Evaluation subset & LIBERO and LIBERO-Plus & 1000 test samples~\citep{drivewam} \\
Initialization & Wan2.2-TI2V-5B + ActionDiT & Pretrained Lingbot-VA~\citep{lingbotVA} \\
\bottomrule
\end{tabular}
\end{table}

\paragraph{PSF hyperparameters.}
For all robotic manipulation baselines and autonomous driving experiments, PSF uses the same three-stage sparsification schedule with boundary layers $\mathcal{B}=\{10,20,25\}$ and retention ratios $\{0.8,0.6,0.4\}$. The DAAR router uses routing dimension $d_r=128$ and $H_r=4$ routing heads, as defined in Eq.~\ref{eq:daar_score}. The selected routing scores are injected into the action-to-world attention logits through the learnable forcing strength $\lambda$ in Eq.~\ref{eq:sparse_attn}, initialized to $\{0.02,0.05,0.10\}$ across the three stages. The sparsity ratio is linearly warmed up during the first 2000 training steps. We do not introduce object masks, grounding annotations, auxiliary reconstruction losses, or extra task-specific supervision.

For DriveWAM, we use the same PSF schedules. The only differences from the manipulation setting are the initial forcing strengths $\lambda=\{0.10,0.15,0.20\}$ and the sparsity warmup. All other training and evaluation settings are kept identical to dense DriveWAM. In the denoising-step ablation, DriveWAM and DriveWAM+PSF use the same video-step sweep $v\in\{1,2,3\}$, action-step sweep $a\in\{1,2,3,5,8,10\}$, and stop video-denoising fraction $f=0.6$~\citep{lingbotVA}.

\paragraph{Fair comparison.}
PSF does not change the DiT depth, hidden dimension, attention heads, visual tokenizer, language encoder, action horizon, optimizer, or training objective of any baseline. It is trained under the same data, optimization, and inference budgets as the corresponding dense WAM.
These matched comparisons evaluate the effect of introducing the
complete PSF pathway; the controlled ablations in
Table~\ref{tab:ablation_efficiency} further examine its components.

\paragraph{Retention schedule and sensitivity.}
The default three-stage schedule retains
\(\{0.8,0.6,0.4\}\) of the candidate visual tokens at routing
boundaries \(\{10,20,25\}\).
The three stages cover 10, 5, and 5 action-DiT layers,
respectively, giving a layer-weighted average retention of
65\% across the routed layers.
This motivates the constant-retention control in
Table~\ref{tab:ablation_efficiency}, which preserves the same
routing boundaries and uses 65\% retention at each stage.
We further evaluate two FastWAM schedules with deepest-stage
retention below 0.4: a three-stage schedule
\(\{0.9,0.6,0.3\}\) and a five-stage schedule
\(\{0.8,0.6,0.4,0.3,0.2\}\).

\subsection{Additional ablation and evaluations.}
\label{app:add_aba_eva}

\textbf{Video and action denoising step ablation.}
We conduct a full denoising-step ablation over both the video and action branches. Tables~\ref{tab:3s} and~\ref{tab:4s} report ADE/FDE at the 3s and 4s prediction horizons on the PhysicalAI test set, sweeping the number of video-denoising steps $v \in \{1,2,3\}$ and action-denoising steps $a \in \{1,2,3,5,8,10\}$. Here, both $v$ and $a$ denote denoising-step counts rather than time durations. Across all evaluated denoising budgets, DriveWAM+PSF consistently improves over the corresponding DriveWAM baseline. Notably, PSF achieves better trajectory prediction than the default dense DriveWAM setting with fewer action-denoising steps, showing that action-aligned visual focusing reduces the need for repeated DiT refinement. This further supports our interpretation that PSF makes each action-denoising step more effective, improving prediction accuracy while enabling faster inference.

\subsection{Matched Intervention on Visual Features}
\label{app:visual_intervention}

\paragraph{Objective.}
We test whether perturbing visual information selected by PSF
impairs action prediction more than perturbing the same amount
of unselected information.
Unlike attention visualization, this intervention directly
measures changes in prediction error following controlled
modifications to visual features.

\paragraph{Evaluation data and token selection.}
We evaluate FastWAM+PSF on 16 in-domain LIBERO
sequences, with four sequences from each task suite.
For each sequence and evaluation seed, we first run clean
inference and record the first router's selections at the
first denoising step.
The selected set is the union of visual-token positions
selected across all 32 action queries; the remaining visual
positions form the unselected set.
These sets are defined from the clean inference pass,
before applying any perturbation.

\paragraph{Matched perturbations.}
We perturb either 10 or 15 selected or unselected visual tokens
at the same pre-DiT feature location.
Gaussian noise has standard deviation equal to 0.5, 1.0,
or 2.0 times the root mean square (RMS) of the clean visual
features.
For each comparison, the two conditions use matched noise
vectors and the same number of perturbed tokens per camera.
We then rerun inference, including routing, rather than
fixing the routing decisions from the clean pass.
The intervention therefore measures the response of the
downstream model to perturbations of information that was
selected or unselected under clean inference.

\paragraph{Metrics and repetitions.}
We compute mean absolute error (L1) and mean squared error
(MSE) against reference actions over all \(32 \times 7\)
action values.
We repeat the evaluation with three evaluation seeds,
matching the inference seed across clean, selected-perturbation,
and unselected-perturbation conditions.
Reported errors are averaged over sequences and evaluation
seeds; these repetitions do not represent independently
trained models.
Relative error increases are calculated with respect to
the corresponding clean-input error.

\begin{table}[t]
\centering
\caption{
\textbf{Matched selected-versus-unselected
visual-feature perturbations.}
Errors are averaged over 16 LIBERO sequences and three
evaluation seeds.
Noise scale is relative to the RMS of clean visual features.
Parentheses denote relative increases over clean-input error;
MSE values are multiplied by 100 for readability.
}
\label{tab:visual_intervention}
\setlength{\tabcolsep}{4pt}
\renewcommand{\arraystretch}{1.1}
\resizebox{\textwidth}{!}{%
\begin{tabular}{lcccc}
\toprule
\textbf{Perturbation}
& \textbf{Selected L1}
& \textbf{Unselected L1}
& \textbf{Selected MSE $\times 100$}
& \textbf{Unselected MSE $\times 100$} \\
\midrule
None
& 0.015284
& 0.015284
& 0.071527
& 0.071527 \\

10 tokens, $0.5\times$
& 0.015866 (+3.81\%)
& 0.015336 (+0.34\%)
& 0.077433 (+8.26\%)
& 0.072502 (+1.36\%) \\

10 tokens, $1.0\times$
& 0.017813 (+16.55\%)
& 0.015465 (+1.19\%)
& 0.104911 (+46.67\%)
& 0.074836 (+4.63\%) \\

10 tokens, $2.0\times$
& 0.022893 (+49.79\%)
& 0.016213 (+6.08\%)
& 0.209453 (+192.83\%)
& 0.082412 (+15.22\%) \\

15 tokens, $0.5\times$
& 0.016161 (+5.74\%)
& 0.015325 (+0.27\%)
& 0.080198 (+12.12\%)
& 0.072448 (+1.29\%) \\

15 tokens, $1.0\times$
& 0.018964 (+24.08\%)
& 0.015605 (+2.10\%)
& 0.119971 (+67.73\%)
& 0.076364 (+6.76\%) \\

15 tokens, $2.0\times$
& 0.026132 (+70.98\%)
& 0.016771 (+9.73\%)
& 0.276806 (+286.99\%)
& 0.087254 (+21.99\%) \\
\bottomrule
\end{tabular}%
}
\end{table}

\paragraph{Results and interpretation.}
As shown in Table~\ref{tab:visual_intervention},
perturbing selected tokens produces larger increases in
both L1 and MSE across both token counts and all three
noise levels.
For example, with 10 tokens and a noise scale of 1.0,
selected-token perturbations increase L1 by 16.55\% and
MSE by 46.67\%, compared with 1.19\% and 4.63\% for
unselected-token perturbations.
This provides behavioral evidence that the evaluated
policy relies more strongly on router-selected visual
information.

\begin{table}[t]
\centering
\footnotesize
\setlength{\tabcolsep}{3pt}
\renewcommand{\arraystretch}{1.0}
\caption{3-second prediction-horizon results on the PhysicalAI test set
(1000 samples, stop denoising fraction $f{=}0.6$~\citep{lingbotVA,drivewam}). We sweep the number of
video-denoising steps $v \in \{1,2,3\}$ and action-denoising steps
$a \in \{1,2,3,5,8,10\}$. Both $v$ and $a$ denote denoising-step counts. Each +PSF value carries a \textcolor{teal}{teal}
subscript showing the relative reduction compared with DriveWAM under the
same denoising-step setting. Bold indicates the best value.}
\label{tab:3s}
\begin{tabular}{cc|cc|cc}
\toprule
& & \multicolumn{2}{c|}{ADE@3s (m) $\downarrow$}
     & \multicolumn{2}{c}{FDE@3s (m) $\downarrow$} \\
\cmidrule(lr){3-4} \cmidrule(lr){5-6}
$v$ & $a$ & DriveWAM & +PSF & DriveWAM & +PSF \\
\midrule
\multirow{6}{*}{$v=1$}
& 1  & 0.853 & \psf{0.683}{-19.9\%} & 1.886 & \psf{1.617}{-14.3\%} \\
& 2  & 0.597 & \psf{0.466}{-21.9\%} & 1.448 & \psf{1.258}{-13.1\%} \\
& 3  & 0.535 & \psf{0.435}{-18.7\%} & 1.363 & \psf{1.218}{-10.7\%} \\
& 5  & 0.484 & \psf{0.424}{-12.4\%} & 1.312 & \bpsf{1.214}{-7.4\%} \\
& 8  & \textbf{0.467} & \bpsf{0.423}{-9.3\%}  & \textbf{1.309} & \psf{1.228}{-6.1\%} \\
& 10 & 0.467 & \psf{0.426}{-8.8\%}  & 1.319 & \psf{1.240}{-6.0\%} \\
\midrule
\multirow{6}{*}{$v=2$}
& 1  & 0.866 & \psf{0.692}{-20.1\%} & 1.920 & \psf{1.649}{-14.1\%} \\
& 2  & 0.610 & \psf{0.477}{-21.8\%} & 1.483 & \psf{1.295}{-12.7\%} \\
& 3  & 0.546 & \psf{0.446}{-18.4\%} & 1.393 & \psf{1.253}{-10.1\%} \\
& 5  & 0.493 & \psf{0.435}{-11.9\%} & 1.335 & \psf{1.247}{-6.5\%} \\
& 8  & 0.474 & \psf{0.433}{-8.6\%}  & 1.327 & \psf{1.260}{-5.1\%} \\
& 10 & 0.474 & \psf{0.436}{-8.0\%}  & 1.336 & \psf{1.270}{-5.0\%} \\
\midrule
\multirow{6}{*}{$v=3$}
& 1  & 0.871 & \psf{0.697}{-19.9\%} & 1.935 & \psf{1.665}{-13.9\%} \\
& 2  & 0.616 & \psf{0.483}{-21.6\%} & 1.499 & \psf{1.312}{-12.5\%} \\
& 3  & 0.551 & \psf{0.451}{-18.1\%} & 1.407 & \psf{1.270}{-9.7\%} \\
& 5  & 0.498 & \psf{0.440}{-11.6\%} & 1.347 & \psf{1.263}{-6.2\%} \\
& 8  & 0.478 & \psf{0.438}{-8.2\%}  & 1.338 & \psf{1.275}{-4.7\%} \\
& 10 & 0.478 & \psf{0.441}{-7.7\%}  & 1.347 & \psf{1.285}{-4.6\%} \\
\bottomrule
\end{tabular}
\end{table}

\begin{table}[t]
\centering
\footnotesize
\setlength{\tabcolsep}{3pt}
\renewcommand{\arraystretch}{1.0}
\caption{4-second prediction-horizon results on the PhysicalAI test set
(1000 samples, stop denoising fraction $f{=}0.6$~\citep{lingbotVA,drivewam}). We sweep the number of
video-denoising steps $v \in \{1,2,3\}$ and action-denoising steps
$a \in \{1,2,3,5,8,10\}$. Both $v$ and $a$ denote denoising-step counts. Each +PSF value carries a \textcolor{teal}{teal}
subscript showing the relative reduction compared with DriveWAM under the
same denoising-step setting. Bold indicates the best value.}
\label{tab:4s}
\begin{tabular}{cc|cc|cc}
\toprule
& & \multicolumn{2}{c|}{ADE@4s (m) $\downarrow$}
     & \multicolumn{2}{c}{FDE@4s (m) $\downarrow$} \\
\cmidrule(lr){3-4} \cmidrule(lr){5-6}
$v$ & $a$ & DriveWAM & +PSF & DriveWAM & +PSF \\
\midrule
\multirow{6}{*}{$v=1$}
& 1  & 1.258 & \psf{1.050}{-16.6\%} & 2.967 & \psf{2.629}{-11.4\%} \\
& 2  & 0.945 & \psf{0.793}{-16.0\%} & 2.465 & \psf{2.239}{-9.2\%} \\
& 3  & 0.878 & \psf{0.761}{-13.4\%} & 2.396 & \bpsf{2.211}{-7.8\%} \\
& 5  & 0.832 & \bpsf{0.755}{-9.3\%}  & \textbf{2.382} & \psf{2.238}{-6.0\%} \\
& 8  & \textbf{0.822} & \psf{0.762}{-7.3\%}  & 2.416 & \psf{2.290}{-5.2\%} \\
& 10 & 0.828 & \psf{0.770}{-7.0\%}  & 2.446 & \psf{2.319}{-5.2\%} \\
\midrule
\multirow{6}{*}{$v=2$}
& 1  & 1.279 & \psf{1.068}{-16.5\%} & 3.022 & \psf{2.689}{-11.0\%} \\
& 2  & 0.966 & \psf{0.814}{-15.7\%} & 2.516 & \psf{2.303}{-8.5\%} \\
& 3  & 0.896 & \psf{0.781}{-12.8\%} & 2.437 & \psf{2.271}{-6.8\%} \\
& 5  & 0.845 & \psf{0.774}{-8.4\%}  & 2.411 & \psf{2.293}{-4.9\%} \\
& 8  & 0.833 & \psf{0.780}{-6.3\%}  & 2.438 & \psf{2.339}{-4.1\%} \\
& 10 & 0.838 & \psf{0.787}{-6.1\%}  & 2.466 & \psf{2.367}{-4.0\%} \\
\midrule
\multirow{6}{*}{$v=3$}
& 1  & 1.288 & \psf{1.078}{-16.3\%} & 3.050 & \psf{2.719}{-10.8\%} \\
& 2  & 0.976 & \psf{0.825}{-15.5\%} & 2.544 & \psf{2.335}{-8.2\%} \\
& 3  & 0.905 & \psf{0.791}{-12.5\%} & 2.462 & \psf{2.302}{-6.5\%} \\
& 5  & 0.853 & \psf{0.784}{-8.1\%}  & 2.432 & \psf{2.322}{-4.5\%} \\
& 8  & 0.839 & \psf{0.790}{-5.9\%}  & 2.456 & \psf{2.367}{-3.7\%} \\
& 10 & 0.844 & \psf{0.794}{-5.9\%}  & 2.483 & \psf{2.394}{-3.6\%} \\
\bottomrule
\end{tabular}
\end{table}

\subsection{Attention Visualization and Additional Qualitative Analysis}
\label{app:attention-vis}

\paragraph{Attention computation.}
For each action query, attention weights are computed by applying
softmax over all keys permitted by the attention mask, including
both visual and action keys. For visualization, we average the
action-to-visual attention weights over attention heads and the
first 10 action tokens, corresponding to the first 0.5 seconds
of actions. We display the visual tokens from the primary camera
at the first conditioning frame as a \(7 \times 7\) spatial grid.

\paragraph{Visualization.}
The gray grids denote visual tokens excluded by the router.
For the retained tokens, attention values are normalized
independently within each panel and overlaid on the input image.
The resulting colors indicate relative attention within that
panel, rather than absolute attention magnitudes across panels.

\paragraph{Additional qualitative examples.}
We visualize PSF action-to-visual attention across manipulation
rollouts under LIBERO-Plus disturbances. The displayed examples
show how attention patterns evolve across DiT layers and rollout
time, including around manipulated objects and interaction regions.
These visualizations illustrate the model's conditioning behavior;
the matched feature intervention in
Appendix~\ref{app:visual_intervention} complements them by testing
the effect of perturbing selected visual information on action
prediction.
\begin{figure}[htbp]
  \centering
  \includegraphics[width=\textwidth]{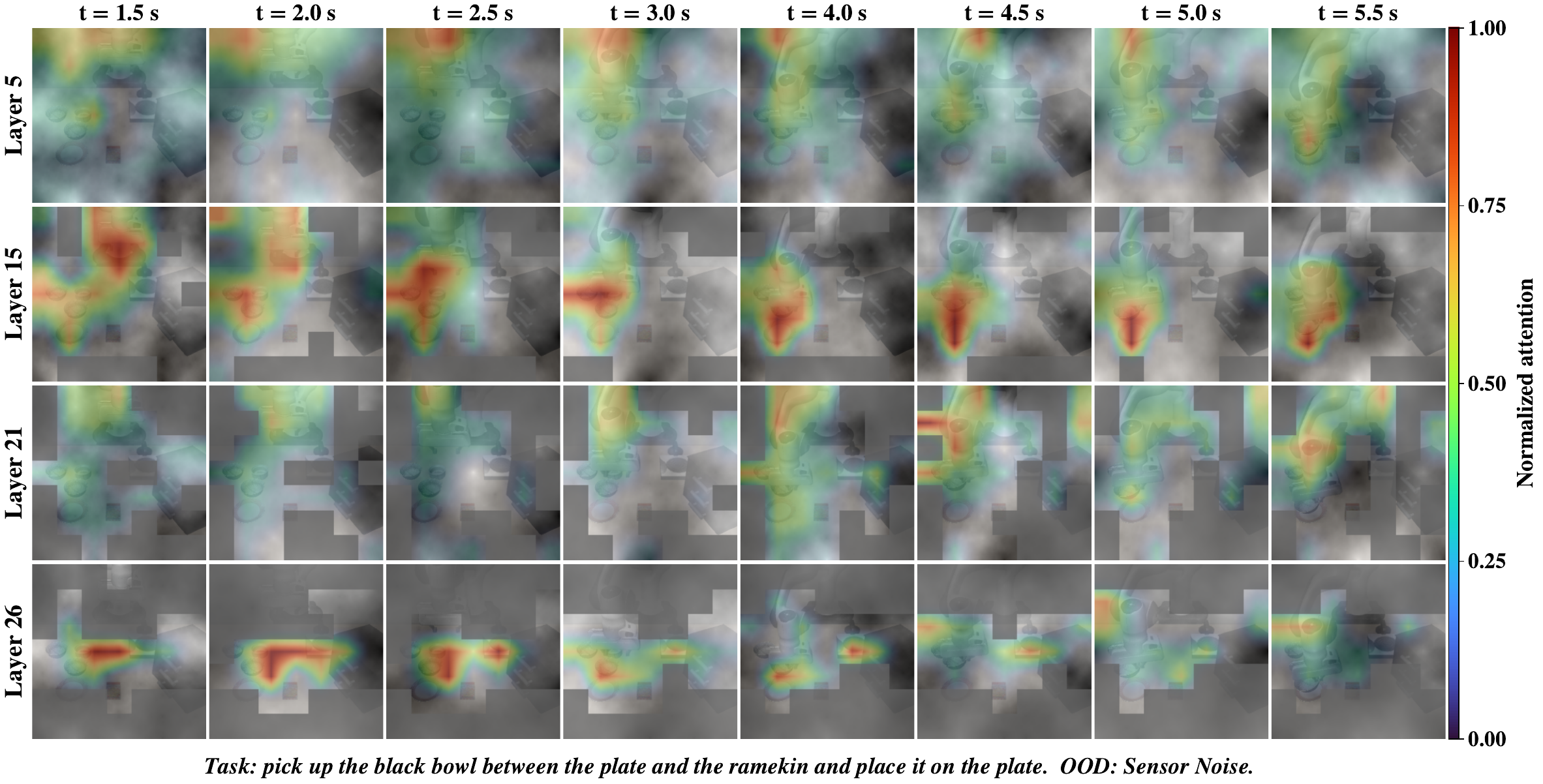}
  \vspace{-3pt}
  \caption{Attention evolution under \textbf{sensor-noise} OOD perturbation
for the task \emph{pick up the black bowl between the plate
  and the ramekin and place it on the plate}. Despite heavy visual sensor noise, attention stays
  anchored to the bowl and the plate across the whole trajectory.}
  \label{fig:app-spatial-1394}
\end{figure}
  \vspace{-1pt}
\begin{figure}[htbp]
  \centering
  \includegraphics[width=\textwidth]{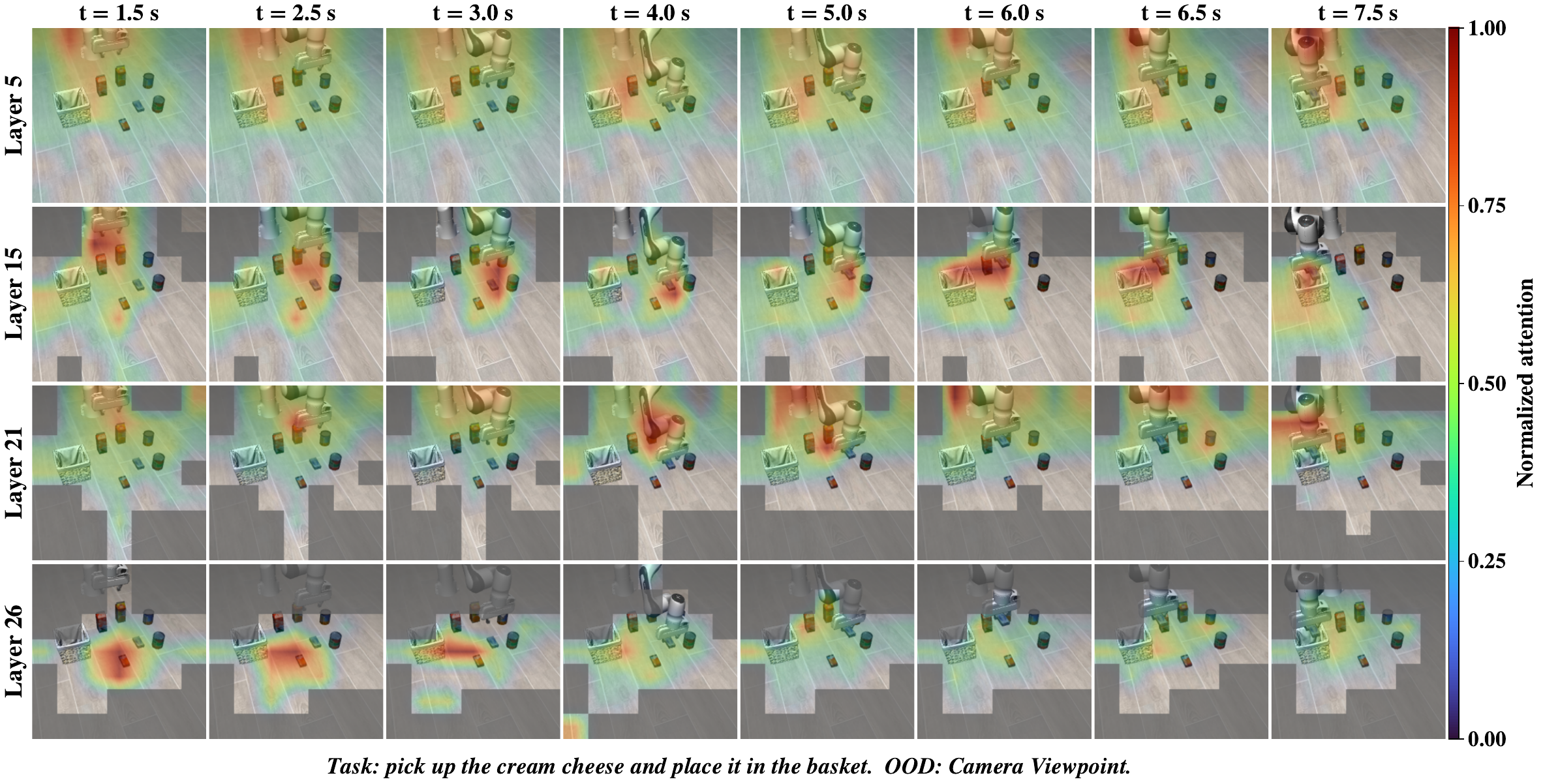}
    \vspace{-3pt}
  \caption{\textbf{Camera-viewpoint} OOD perturbation
  (move $x{=}20,\,y{=}15$) for the task \emph{pick up the cream
  cheese and place it in the basket}. The attended region follows the
  cream-cheese and the basket, confirming that the
  sparse router tracks the manipulated object rather than a fixed
  camera-pose.}
  \label{fig:app-object-678}
\end{figure}

\begin{figure}[htbp]
  \centering
  \includegraphics[width=\textwidth]{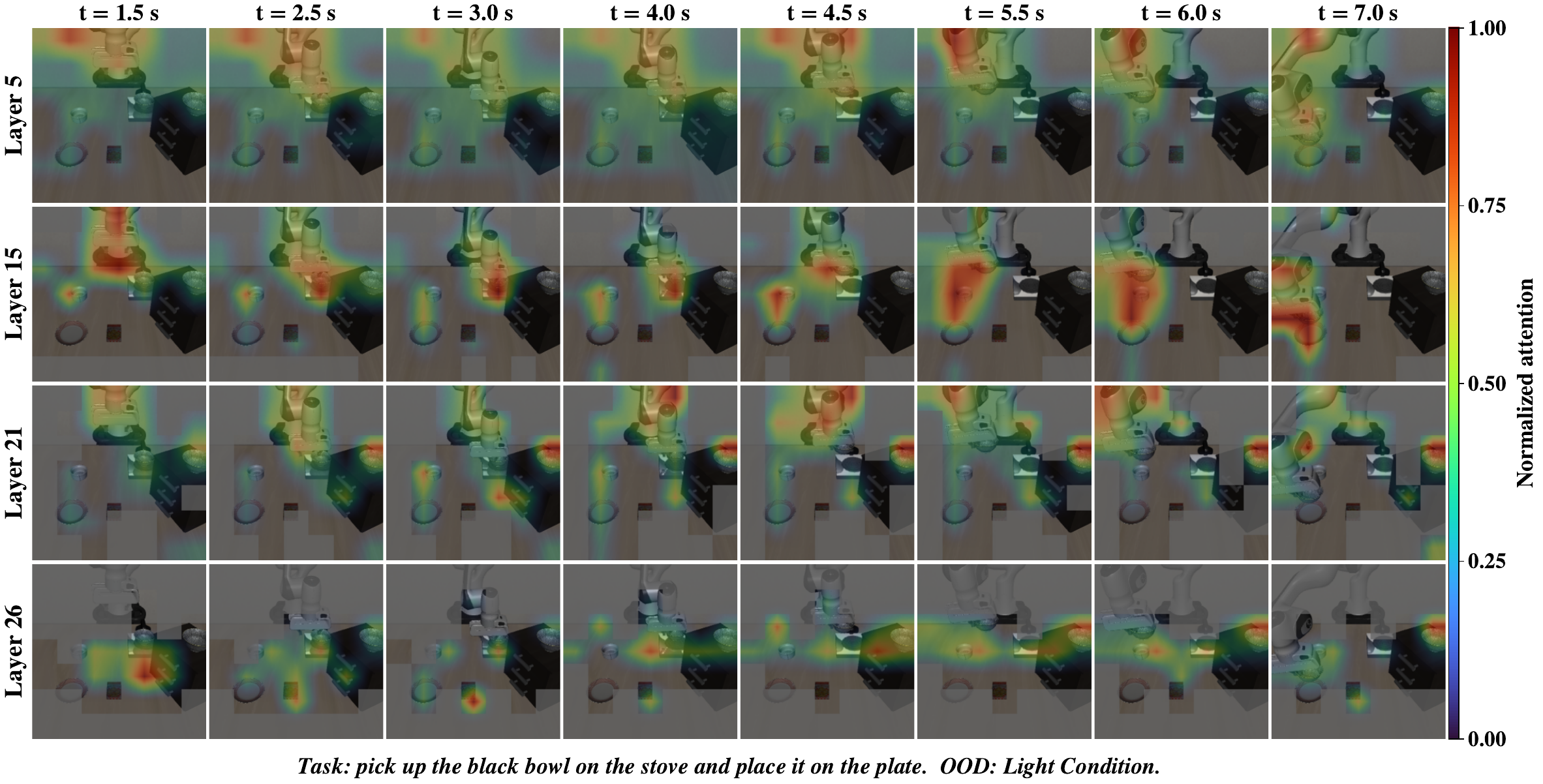}
  \caption{Attention under \textbf{lighting} OOD perturbation (light condition
  2) for the task \emph{pick up the black bowl on the stove and place it on the
  plate}, where the manipulated object lies on the \emph{left} side of the
  scene. Attention concentrates on the bowl/stove region and shifts toward the
  plate during placement, showing temporally evolving, manipulation-aligned
  selectivity under illumination change.}
  \label{fig:app-spatial-2357}
\end{figure}

\begin{figure}[htbp]
  \centering
  \includegraphics[width=\textwidth]{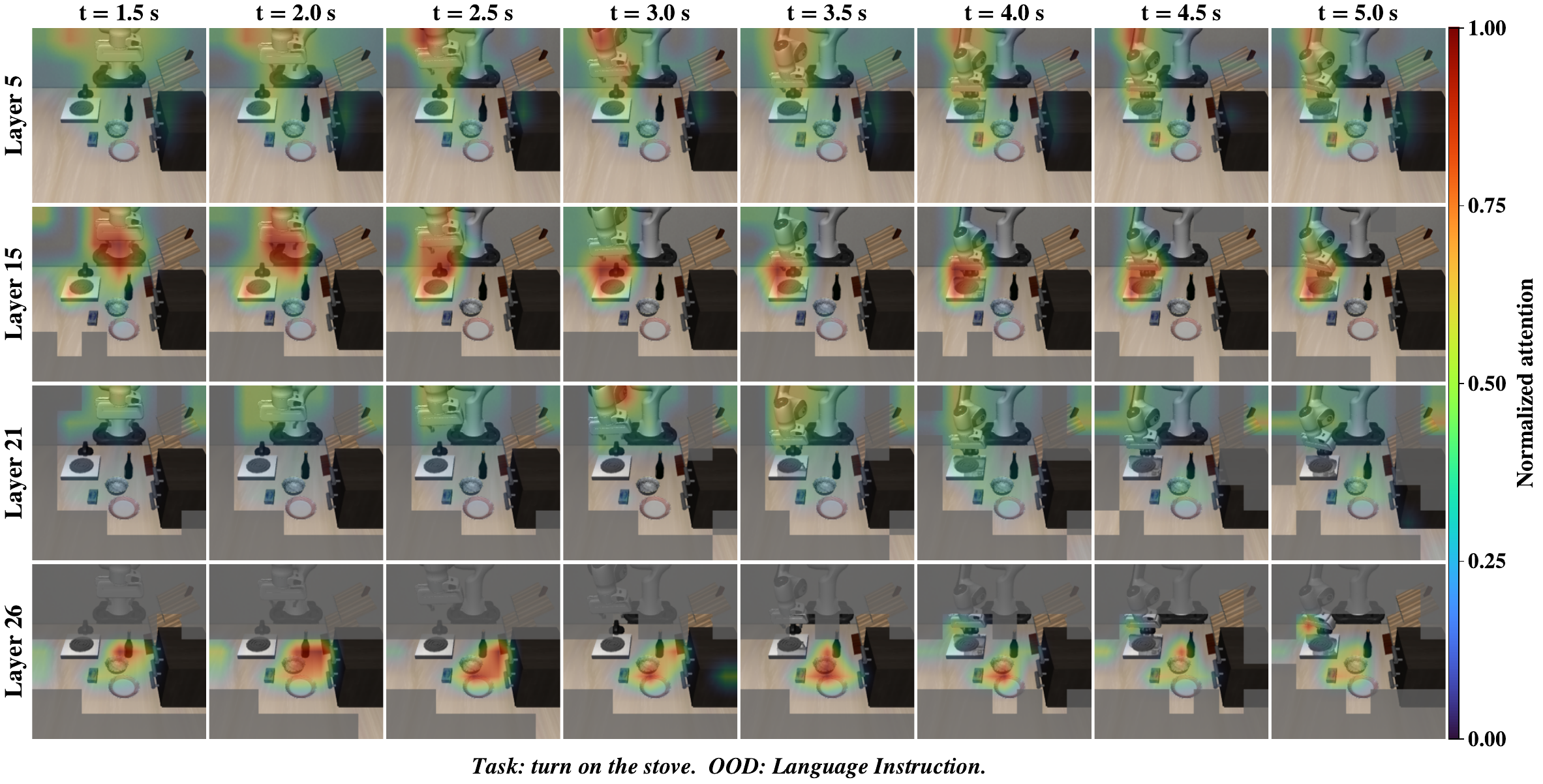}
  \caption{Attention under \textbf{language-instruction} OOD perturbation
  (paraphrase variant 5) for the task \emph{turn on the stove}. Although the
  instruction wording differs from training, the attended region consistently
  covers the stove knob throughout the brief interaction, demonstrating that
  the router's selectivity is grounded in the scene/task and is invariant to
  the linguistic surface form.}
  \label{fig:app-goal-1387}
\end{figure}

\begin{figure}[htbp]
  \centering
  \includegraphics[width=\textwidth]{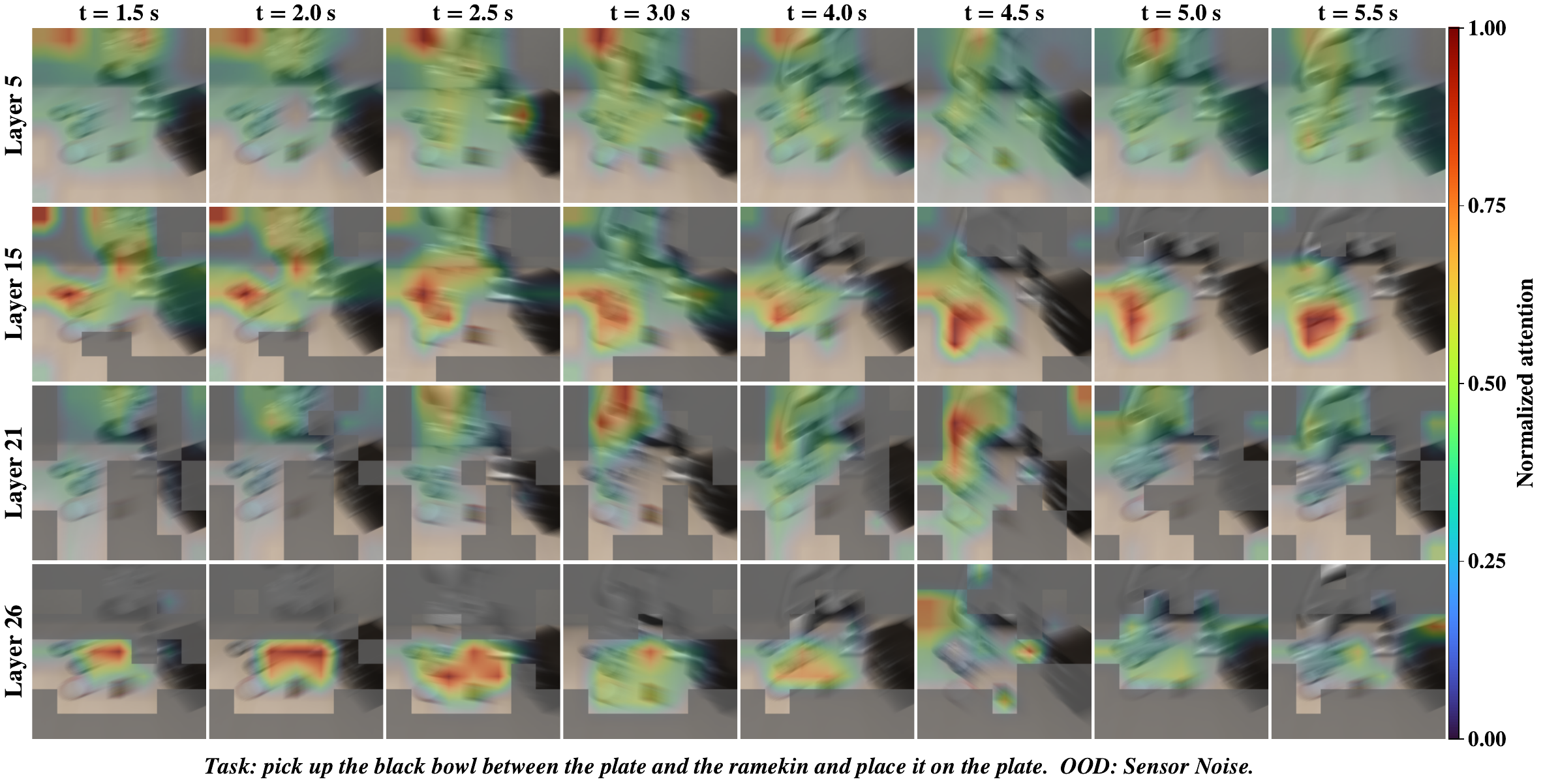}
  \caption{Attention under \textbf{sensor-noise} OOD perturbation (noise level
  10, milder than Fig.~\ref{fig:app-spatial-1394}) for the same task
  \emph{pick up the black bowl between the plate and the ramekin and place it
  on the plate}. Compared with the heavier-noise counterpart, attention is more
  sharply localized on the bowl while the contact-anchored pattern is
  preserved, indicating graceful degradation under increasing noise.}
  \label{fig:app-spatial-1381}
\end{figure}

\begin{figure}[htbp]
  \centering
  \includegraphics[width=\textwidth]{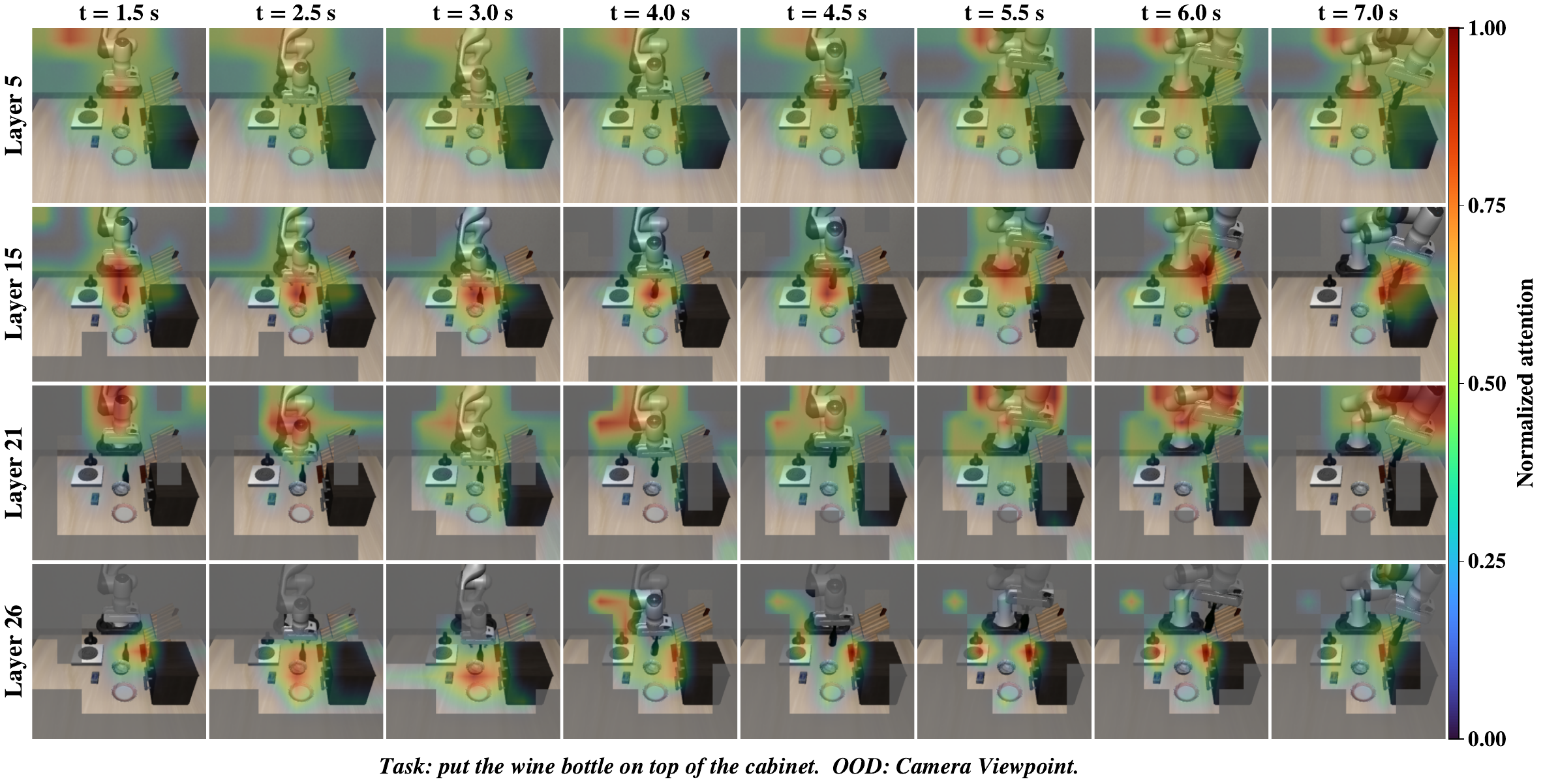}
  \caption{Attention under \textbf{camera-viewpoint} OOD perturbation
  (depth-only shift $z{=}123$) for the task \emph{put the wine bottle on top of
  the cabinet}, where the manipulated object is on the \emph{right} side of the
  scene. The attended region follows the wine bottle and the cabinet top
  throughout, providing a counter-example to a hypothesized left-positional
  dataset bias: when the manipulation is on the right, the sparse router
  attends to the right.}
  \label{fig:app-goal-743}
\end{figure}

\end{document}